\documentclass{article}

\usepackage{iclr2027_conference,times}

\usepackage{amsmath,amssymb}
\usepackage{graphicx}
\usepackage{booktabs}
\usepackage{multirow}
\usepackage{xcolor}
\usepackage{hyperref}
\usepackage{url}
\usepackage[nameinlink,capitalize]{cleveref}
\usepackage{enumitem}
\usepackage{makecell}
\usepackage[svgnames]{xcolor}
\usepackage{ulem}
\usepackage{graphicx}
\usepackage{subcaption}
\usepackage[font=small]{caption}
\usepackage{comment}
\usepackage{enumitem}

\usepackage{amsmath,amsfonts,bm}

\def\eqref#1{equation~\ref{#1}}

\def\1{\bm{1}}

\DeclareMathAlphabet{\mathsfit}{\encodingdefault}{\sfdefault}{m}{sl}
\SetMathAlphabet{\mathsfit}{bold}{\encodingdefault}{\sfdefault}{bx}{n}

\usepackage{xcolor}
\usepackage{algorithm} 
\usepackage{algpseudocode}
\usepackage{xcolor}
\usepackage{colortbl}
\usepackage{caption}

\definecolor{coveragemagenta}{RGB}{208,0,208}
\definecolor{relativegreen}{RGB}{127,179,107}
\definecolor{ditorange}{RGB}{219,155,36}
\newcommand{\myheading}[1]{\vspace{1ex}\noindent\textbf{#1}}

\title{DrivENVS: Generative Novel View Synthesis from Monocular Driving Videos}

\author{
Phuc Nguyen$^{1,2, *}$ \qquad
Samin Khan$^{2}$ \qquad
Ming C. Lin$^{1}$ \qquad
Sudipta N. Sinha$^{2}$ \\
\\
$^{1}$University of Maryland, College Park \\
$^{2}$Stack AV \\
}

\iclrfinalcopy 

\newcommand{\phuc}[1]{{\color{red}\textit{[Phuc: #1]}}}

\newcommand{\sudipta}[1]{{\color{blue}\textit{[Sudipta: #1]}}}

\begin{document}

\maketitle
\begingroup
\renewcommand{\thefootnote}{*}
\footnotetext{work done during an internship at Stack AV.}
\endgroup

\begin{figure}[!ht]
    \centering
{\hypersetup{hidelinks}
\href{https://4dnvs-drive.github.io/}
{\textcolor[HTML]{C2185B}{\texttt{https://4dnvs-drive.github.io/}}}
\par}
\vspace{2mm}
    \includegraphics[width=\linewidth]{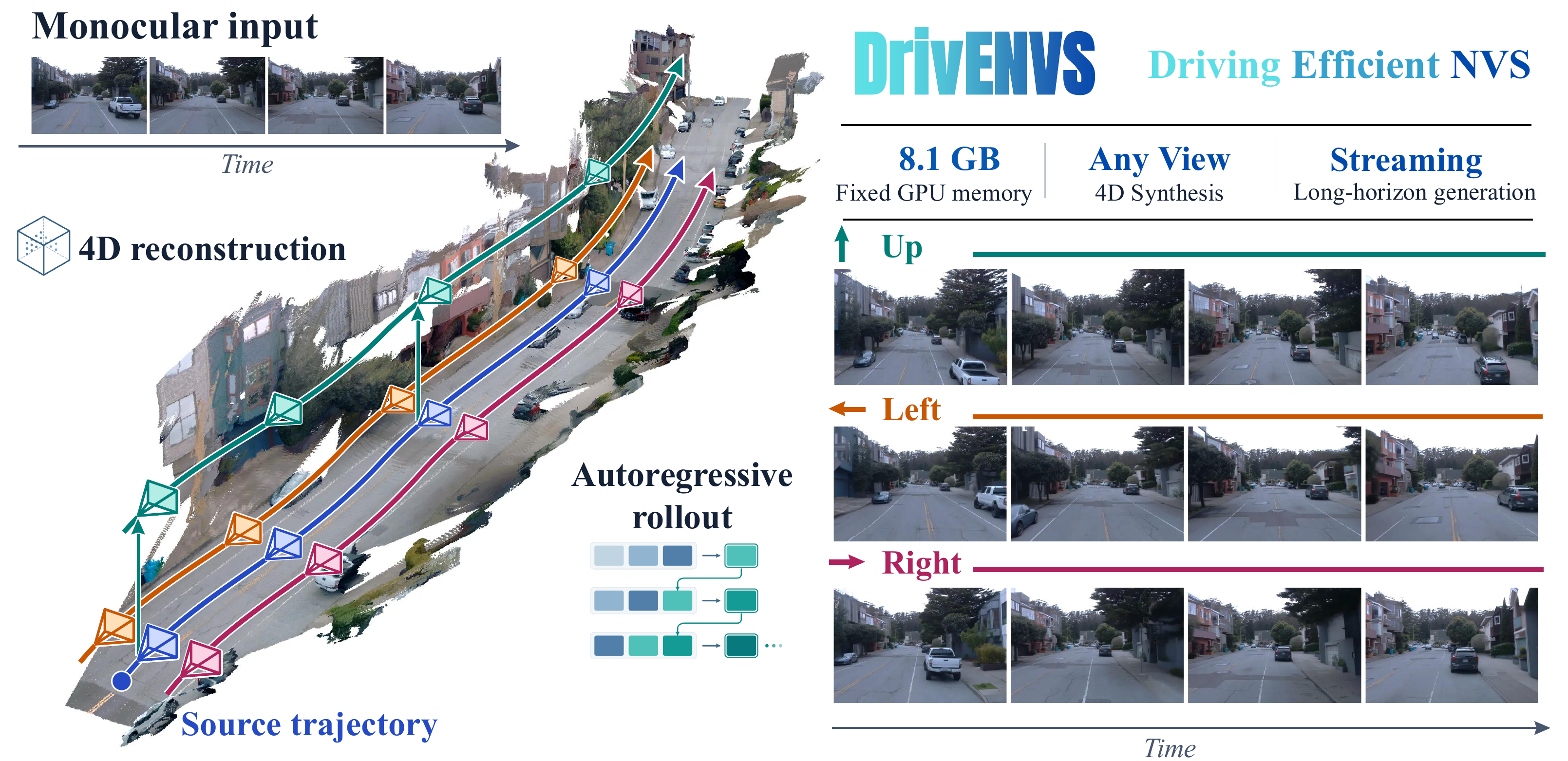}
    \caption{
    \textbf{Efficient generative novel view synthesis from monocular driving videos.}
    Given a monocular driving video, DrivENVS reconstructs a motion-aware 
    4D representation of the scene, capturing both static geometry and 
    dynamic objects over time. The reconstructed scene provides geometric 
    guidance for synthesizing novel views along user-specified camera 
    trajectories, demonstrated here with upward, leftward, and rightward 
    translations from the source trajectory. Through autoregressive frame-wise synthesis, DrivENVS generates temporally coherent videos while maintaining geometric consistency.
    Unlike conventional video diffusion models, our streaming inference 
    enables long-horizon video generation with a constant peak GPU memory 
    of 8.1\,GB across any given input trajectory.
    }
    \label{fig:teaser}
\end{figure}

\begin{abstract}
Generative novel view synthesis (NVS) methods for dynamic scenes typically reconstruct a full 4D representation of the scene and then generate refined video outputs using a video diffusion model (VDM), conditioned on the rendered views of the 4D structure. However, conventional VDMs require extensive training, exhibit significant memory inefficiency, and remain constrained to generating short video sequences.  We present \textbf{DrivENVS}, an efficient alternative to VDM-based enhancement that employs a few-step image-diffusion model to sequentially refine coarse rendered views into a realistic and temporally coherent video. A key architectural novelty is an efficient conditioning mechanism that involves leveraging several reference frames selected from the source video using a reconstruction-aware strategy. Incorporating relative camera pose and capture time-step information for reference frames also provides useful spatio-temporal context. Across nuScenes, Waymo, and Argoverse 2, DrivENVS outperforms baseline methods on video quality metrics in challenging NVS settings, while also providing memory-efficient inference and enabling the generation of extended video sequences.

\end{abstract}
\section{Introduction}
\label{sec:introduction}

Dashcam videos are a rich source of diverse traffic scenarios that are useful for developing autonomous driving systems. However, these videos are typically monocular, differ in calibration from multi-camera rigs mounted on autonomous vehicles (AVs) and capture the scene from a very different perspective, resulting in an embodiment gap for AVs~\citep{wang2026sensor2sensor}. To reduce the gap, these videos must be re-rendered with a different calibration and from camera viewpoints along a new trajectory in the scene. This task requires a solution for novel view synthesis (NVS) from monocular videos for dynamic scenes -- an actively explored research challenge.

Generative NVS is currently the dominant approach for this setting. Broadly, these approaches first run 4D reconstruction to recover scene representations that are used to render novel views. However, these views tend to have visual artifacts, and a video diffusion model (VDM) with geometric conditioning mechanisms is often used to fix the artifacts and generate the final photorealistic video. VDMs are expensive to train, need massive data curation efforts, and have high runtime memory usage. Furthermore, single-pass generation is limited to short sequences (typically $\approx 5$ seconds), while multi-pass generation for longer videos often lacks spatiotemporal consistency.

Efficient image diffusion-based methods exist for fixing NVS artifacts
~\citep{wu2025difix,liu20243dgs,wei2026gsfix3d}.
Specifically,~\cite{wu2025difix} proposes an effective reference mixing layer that enables reference image conditioning, enabling effective removal of rendered artifacts in novel views.
However, these methods cannot handle dynamic scenes. In contrast, autoregressive methods~\citep{zhang2026harmonizer,wang2026sensor2sensor} can generate long videos of dynamic scenes but lack the conditioning mechanisms needed for geometry-grounded generative NVS.

In this paper, we show that the memory-intensive VDMs used in generative 4D NVS can be replaced by an image diffusion architecture that (1) generates {\it long, temporally coherent videos} via frame-wise generation with a fixed-length temporal context, (2) is grounded in 4D reconstruction but with a novel {\it reference-frame conditioning mechanism}, and (3) enables {\it memory efficient} inference. 

We present \textbf{DrivENVS}, a spatiotemporally-coherent framework for generative 4D NVS in driving scenes. DrivENVS integrates a practical motion-aware 4D reconstruction front end with an autoregressive image-diffusion neural enhancer. From a monocular video, our reconstruction stage, tailored for dynamic driving scenes, uses off-the-shelf foundation models to infer moving geometry, aggregate static geometry over time, and renders coarse views from a novel camera trajectory.
The neural enhancer refines the coarse views by correcting rendering artifacts and filling in occluded regions. To exploit dense, smoothly varying views of the scene from many viewpoints common in driving videos, the enhancer not only conditions on coarse renderings and past generated frames for 4D consistency, but also incorporates novel conditioning mechanisms for leveraging source video frames, their poses, and timesteps, as a strong generative prior for spatio-temporal scene context.

This paper presents the following technical contributions:
\begin{enumerate}[leftmargin=*]
\item A new \textbf{geometric multi-reference conditioning} mechanism based on using the 3D reconstruction to rank source video frames by their relevance to a specific target view and selecting top-$k$ ($k\in [8,16]$) frames for reference frame conditioning. We propose jointly processing the top-$1$ reference along with the target tokens to anchor scene structure and appearance.
To exploit multiple reference frames without the quadratic cost of joint attention over all frames, we propose an efficient cross-attention mechanism to inject information from multiple posed reference frames into the diffusion backbone.
\item A \textbf{relative camera-time conditioning} for reference frames to explicitly encode each reference frame's pose and timestamp relative to the target view is introduced. These conditioning signals make the image-diffusion architecture geometrically and temporally-aware during appearance transfer from source frames at different timesteps, reduce the probability of inconsistent fusion of dynamic geometry, and encourages generated videos faithful to the source videos.
\end{enumerate}

We evaluate DrivENVS on \textsc{nuScenes}~\citep{caesar2020nuscenes}, \textsc{Waymo}~\citep{sun2020scalability}, and \textsc{Argoverse~2}~\citep{wilson2023argoverse} across translated and side-facing novel camera trajectories. Under controlled training with identical training data and backbones, DrivENVS reduces FVD by ${\bf 28.8}\%$ and LPIPS by ${\bf 21.8}\%$ on average relative to \textsc{Difix}~\citep{wu2025difix} and \textsc{DiffusionHarmonizer}~\citep{zhang2026harmonizer}. Despite using a compact 2B image-DiT backbone rather than the 14B video-DiT of \textsc{NeoVerse}~\citep{yang2026neoverse}, DrivENVS achieves competitive quality while reducing peak inference memory from $88$\,GB to $8$\,GB (greater than a factor of {\bf 10}) and supporting long-video generation, demonstrating a practical alternative to large VDMs for generative 4D NVS.

\section{Related Work}
\label{sec:related-work}

\noindent \textbf{4D Reconstruction and NVS.}
Early NVS methods render novel views primarily by warping and blending nearby posed input views~\citep{debevec1996siggraph,buehler2001unstructured,sinha2009ibr,chaurasia2013siggraph,penner2017soft3d, hedman2018deepblending}, but require accurate geometric proxies and densely sampled multi-view images for 3D reconstruction. Newer methods recover novel views by learning NeRFs~\citep{mildenhall2020nerf} or optimizing 3D Gaussians (3DGS)~\citep{kerbl20233dgs} per scene, or by training deep architectures~\citep{riegler2020fvs,wang2021ibrnet} to generalize across scenes. 3DGS extensions can incorporate LiDAR, model traffic scenes and dynamic road actors~\citep{yan2024streetgaussians, hess2025splatad, yang2025genassets, song2026confixgs, liang2026driveregen, keidar2026dyrad}, and handle dynamic scenes~\citep{tonderski2024neurad,wu20244dgs}. ViT-based feedforward architectures can nowadays predict depth, camera pose, scene geometry, and 4DGS representations from uncalibrated videos~\citep{wang2025vggt,nguyen2026openvo,yang2026neoverse, song2026envision4d, yang2026drive3r}, making dynamic NVS from monocular videos increasingly practical~\citep{chen2025cognvs,yu2025trajectorycrafter, hong2026fl4n}.

\noindent\textbf{Image Diffusion and Generative NVS.}
Image diffusion models have been used to correct reconstruction artifacts and synthesize plausible content for unobserved regions~\citep{liu20243dgs,wu2025difix,fischer2025flowr,dong2026oneshot,xu2026fewglimpses,wei2026gsfix3d,fan2025freesim}. These approaches range from efficient single- or few-step models~\citep{wu2025difix,parmar2024onestep,dong2026oneshot} to latent diffusion architectures augmented with geometric controls~\citep{wei2026gsfix3d,fan2025freesim}.~\cite{wu2025difix}, in particular, jointly processes a rendered target view and a source reference, providing effective appearance guidance for single-frame refinement. However, independently refining each frame does not enforce temporal consistency, while extending joint attention to multiple references substantially increases computation and memory.~\cite{zhang2026harmonizer} addresses temporal consistency by autoregressively conditioning the current frame on previously generated frames and introducing flow-based supervision. However, its conditioning is designed for image harmonization rather than NVS across changing viewpoints and lacks reconstruction-derived visibility, cross-view correspondence, and relative camera-time cues.~\cite{wang2026sensor2sensor} similarly generates videos autoregressively, translating monocular dashcam footage into a predefined multi-camera AV sensor suite. However, it does not use an explicit 4D reconstruction to ground inference. Moreover, its target-camera calibration is encoded by a model trained on a large, specifically curated dataset, tying generation to a predefined sensor rig.
\textit{Thus, existing image-diffusion methods either lack NVS-specific geometric reasoning or remain tied to a fixed target-camera rig.} DrivENVS addresses these limitations through explicit 4D grounding, geometry-aware multi-reference conditioning and relative camera-time conditioning, enabling generation along user-specified camera trajectories without 
the need to retrain for a new camera rig.

\noindent\textbf{Video-Diffusion and NVS.}
Existing VDM-based methods fall into two categories. \textbf{The first group} uses video priors to refine novel-view sequences rendered from static 3D representations~\citep{delutio2026artifixer,vuong2026fixanything,yu2024viewcrafter,liu20243dgs}. As coarse renderings encode geometry and camera motion, these methods can improve visual quality and multi-view consistency. \textit{However, their static-scene formulation makes them unsuitable for time-varying geometry and dynamic 4D NVS}.
\textbf{The second group} conditions VDMs on rendered views of a dynamic 4D reconstruction from target views~\citep{ren2025gen3c,zhu2026worldfrommotion,yang2026neoverse, liu2026openlongtail,ghosh2026dash2sim, xu2026driverender}, while jointly generating multiple frames to encourage spatio-temporal consistency. Other conditioning signals include source video frames~\citep{yu2025trajectorycrafter,lin2026vista4d}, point-cloud depth~\citep{wang2025freevs}, 3D tracks~\citep{qiao2026track2view, zhang2026generative, lee2026mvtrack4gen, vu2026unicamo}, Pl\"ucker ray embeddings~\citep{chen2026vggtdiff}, scenario-map~\citep{kwak2026driveblox}, and joint camera-time encodings~\citep{he2024cameractrl,wu2024cat4d}.
\textit{Despite their benefits, VDM backbones are expensive to train and deploy}. Bidirectional VDMs jointly denoise fixed-length spatiotemporal windows to reduce temporal inconsistency, resulting in high memory usage. Causal variants~\citep{delutio2026artifixer} support longer sequences but require additional distillation and remain computationally expensive. 
Training them also requires extensive synthetic or real multi-view footage~\citep{bai2025recammaster}, or per-scene preprocessing~\citep{yu2025trajectorycrafter}. DrivENVS instead uses an efficient 4D reconstruction method to curate training pairs directly from monocular videos and needs neither synchronized multi-view videos nor costly preprocessing. 

\section{Method}
\label{sec:method}


Given an input video $\mathcal{V}$ = $\{(\mathbf{I}_{i},\mathbf{K}_{i},\mathbf{T}_{i})\}_{i=1}^{N}$ containing $N$ RGB frames, 
where $\mathbf{I}_{i}$, $\mathbf{K}_{i}$, and $\mathbf{T}_{i}$ denote the $i$-th frame, camera intrinsics, and extrinsic pose respectively, our method generates $N$ RGB frames depicting the scene rendered from a user-specified camera trajectory denoted by $\{(\mathbf{K}_{i}^{\prime},\mathbf{T}_{i}^{\prime})\}_{i=1}^{N}$. First, a 4D scene pointcloud $\mathcal{P}$ is reconstructed from $\mathcal{V}$ and a coarse novel view $\widetilde{\mathbf{I}}_{i}^{}$ is rendered from $\mathcal{P}$. Then, the neural enhancer $f_{\theta}$ refines the coarse view to yield the output frame,
\[
\widehat{\mathbf{I}}_{i}^{}
=
f_{\theta}
\left(
\widetilde{\mathbf{I}}_{i}^{},
\mathbf{K}_{i}^{\prime},
\mathbf{T}_{i}^{\prime},
\mathcal{V}_{i}^{r},
\widehat{\mathbf{I}}_{<i}^{}
\right),
\]
where, $\mathcal{V}_{i}^{r}\subseteq\mathcal{V}$ and $\widehat{\mathbf{I}}_{<i}^{}$ denote reference frames and a few preceding generated frames respectively.

\myheading{4D Reconstruction and Motion Analysis.}
Our 4D pointcloud $\mathcal{P}$ contains a static pointcloud $\mathcal{P}^s$ and dynamic points $\{\mathcal{P}^d_{i}\}_{i=1}^{N}$ where, $\mathcal{P}^d_{i}$ denotes dynamic points observed in the $i$-th frame.
We use DA-3~\citep{lin2025depthanything} to first recover consistent depth maps from $\mathcal{V}$. Using the known calibration, we transform depth maps into per-frame pointclouds in world coordinates. Naively aggregating these pointclouds will produce motion trails for moving objects. Thus, we next segment out moving objects from the pointcloud and avoid fusing them across time. 
To segment moving object points, we use SAM~3~\cite{carion2025sam} to segment and track vehicles and pedestrians in $\mathcal{V}$ and transfer the instance labels to the per-frame pointclouds. For each tracked instance, we project 
the per-frame 3D points associated with it into the bird's-eye-view (BEV) plane and compute centroids for the subset of points in each frame. We then calculate the geometric median of the set of centroids and subsequently compute the mean deviation between the centroids of the track and the track center.
We classify the object as stationary when the deviation is $<\tau_{\mathrm{mot}}$ or dynamic otherwise, where $\tau_{\mathrm{mot}}$ is a threshold. Static scene and static object points are aggregated into $\mathcal{P}^s$, whereas dynamic points $\{\mathcal{P}^d_{i}\}_{i=1}^{N}$ remain time-indexed.
To render the $i$-th novel view $\widetilde{\mathbf{I}}_{i}^{}$ from $\mathcal{P}$, the points $\mathcal{P}^{s} \cup \mathcal{P}^{d}_{i}$ are fused on the fly and projected into the target view with standard z-buffering. This simple method enables good static scene completion while avoiding motion trails for moving objects.

\myheading{Training Data Curation via Double-Reprojection.}
To train the neural enhancer, we need coarse rendered novel views paired with ground truth images. Such image pairs are abundant in multi-view video footage, but unfortunately not in our monocular dynamic video footage. Inspired by~\citep{yu2025trajectorycrafter, ren2025gen3c} we design a driving-specific, two-pass double-reprojection strategy that leverages our motion-aware 4D reconstruction to construct pixel-aligned training pairs directly from monocular dynamic videos.
For frame $i$, we sample a virtual target camera by perturbing its source camera pose and z-buffer-splat the corresponding point cloud $\mathcal{P}_i$ into the target view to obtain a visibility-aware rendering.
Specifically, we compare per-point depth $d(p)$ for the point projected at $p$ to $\mathbf{D}(q)$ for $q \in \mathcal{N}(p)$, where $\mathcal{D}$ is the target view's z-buffer and $\mathcal{N}$ denotes neighboring pixels of $p$. The points visible in the target view are projected back into the source camera view to produce a \textit{virtual} coarse rendered view that is pixel-aligned with the source video frame. To fill holes in the coarse view by leveraging past and future frames, in a second pass, we project the static points $\mathcal{P}^{s}$ to fill as many holes as possible. A binary coverage mask $\mathbf{C}_{i}^{}$, whose value is one at covered pixels and zero at holes, is also exported. 
These
$(\mathbf{C}_{i}^{},\widetilde{\mathbf{I}}_{i}^{},
\mathbf{I}_{i})$ tuples are computationally efficient to compute, enabling practical dataset curation and preprocessing. Details are described in the Appendix~\ref{sec:app:sec:4drecon}

\begin{figure*}[t]
\vspace*{-0.5em}
  \centering
  \includegraphics[width=0.8\linewidth]{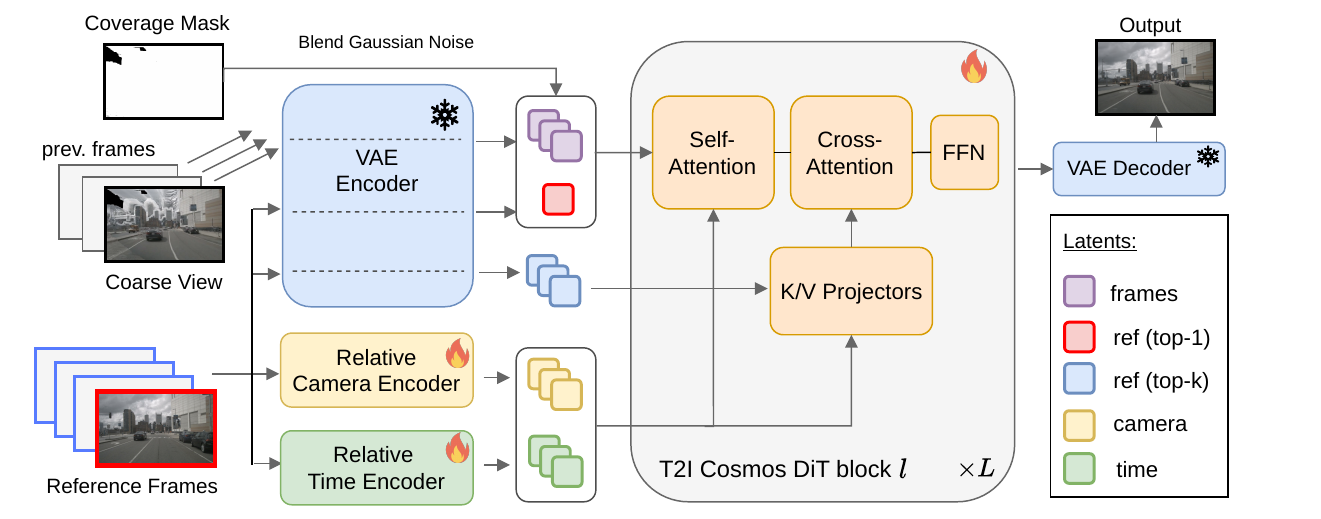}
   \vspace{-7pt}
   \caption{\textsc{\bf Neural Enhancer Architecture.} The inputs are the coarse rendered view, a coverage mask, a set of reference frames, and previously generated frames. Our model exploits several posed reference images and injects latents derived from them into the self attention and cross attention layers of the diffusion backbone.}
   \label{fig:fig-arch-pipeline}
   \vspace{-15pt}
\end{figure*}

\subsection{Efficient Few-step Neural Enhancer}

In this section, we present the design of our neural enhancer (\cref{fig:fig-arch-pipeline}), which builds on~\textsc{Harmonizer}~\citep{zhang2026harmonizer}.
However, ~\textsc{Harmonizer} was designed mainly for enhancing synthetic imagery inserted into real videos. Thus, it was not explicitly designed to encode view-dependent effects and temporal changes in scene appearance observed across multiple video frames, a factor that is crucial for  accurate novel view synthesis (NVS). Thus, in our neural enhancer architecture, we retain~\textsc{Harmonizer}'s efficient T2I backbone, its design for temporal context conditioning for sequential frame generation, as well as the two-phase training schedule that first trains a single-frame enhancer, and then finetunes it along with temporal loss computed from preceding frames. 

We propose three additions to make our neural enhancer more suitable for NVS. First, we replace the single-step image enhancer with a few-step enhancer based on \textit{rectified flow}. 
Second, we propose a novel \textit{geometric multi-reference conditioning} mechanism aimed at efficiently leveraging multiple relevant source video frames to transfer scene appearance from them to the target views. 
Third, we add~\textit{relative camera-time conditioning} to let the model exploit camera pose and time information for the reference views relative to the target view.

\myheading{Few-step Enhancer using Rectified Flow.} 
Most single-step diffusion models~\citep{wu2025difix,zhang2026harmonizer} directly predict the final image from a coarse image using a fixed diffusion timestep $\tau$, but do not distinguish valid pixels from holes in the coarse image. ~\cite{delutio2026artifixer} proposed \textit{opacity mixing} to blend Gaussian noise to video latents in unobserved regions
and refined these blended latents using a video diffusion model. We adopt this idea to image latents and single frame generation, using our binary coverage mask $\mathbf{C}_i$ from point rendering as the opacity mask.

Let $\mathcal{E}$ denote the frozen VAE encoder, and $\widetilde{\mathbf{z}}_{i}=\mathcal{E}(\widetilde{\mathbf{I}}_{i})$ and $\mathbf{z}_{i}^{}=\mathcal{E}(\mathbf{I}_{i}^{})$ denote the coarse and clean latents, respectively. We resize the coverage mask $\mathbf{C}_{i}^{}$ to the latent resolution, which we denote as $\mathbf{A}_{i}$, sample $\boldsymbol{\epsilon}\sim\mathcal{N}(\mathbf{0}, \mathbf{I})$, and then obtain the blended coarse latents
$\mathbf{z}_{i}^{\mathrm{init}} = \mathbf{A}_{i}\odot\widetilde{\mathbf{z}}_{i} +(1-\mathbf{A}_{i})\odot\boldsymbol{\epsilon}$.

Instead of single-step diffusion, we formulate our task of refining the blended latents 
$\mathbf{z}_{i}^{\mathrm{init}}$ into clean latents $\mathbf{z}_{i}$ using \textit{rectified flow}~\citep{liu2023rectifiedflow}.
The inputs to the rectified flow model $\mathbf{v}_{\theta} (\mathbf{z},\tau,\mathbf{c})$ are the latent $\mathbf{z}$, timestep $\tau$, and condition $\mathbf{c}$, and it predicts a velocity vector in latent space that is added to $\mathbf{z}$ to perform an iterative update. 
Training rectified flow is simpler when paired data is available. For each $\mathbf{z}_{i}^{init}$ in the source distribution, we know its matching $\mathbf{z}_i$ in the target distribution. Thus, we sample interpolated latents and velocities from ($\mathbf{z}_{i}^{init}$, $\mathbf{z}$) for a random $\tau\sim p_{\mathrm{train}}$, as follows.
\begin{equation}
    \mathbf{z}_{i,\tau}
    =
    (1-\tau)\,\mathbf{z}_{i}^{}
    +\tau\,\mathbf{z}_{i}^{\mathrm{init}},
    \quad
    \mathbf{v}_{i}^{*}
    =
    \mathbf{z}_{i}^{\mathrm{init}}-\mathbf{z}_{i}^{}.
\end{equation}

Following~\cite{albergo2022building,lipman2022flow,liu2023rectifiedflow}, we supervise the predicted velocity for the interpolated latent samples by minimizing the following loss.
\begin{equation}
    \mathcal{L}_{\mathrm{RF}}
    =
    \mathbb{E}_{i,\tau,\boldsymbol{\epsilon}}
    \left[
        w(\tau)
        \left\|
            \mathbf{v}_{\theta}
            (\mathbf{z}_{i,\tau},\tau,\mathbf{c}_{i})
            -
            \mathbf{v}_{i}^{*}
        \right\|_{2}^{2}
    \right],
\end{equation}
where in our case, $\mathbf{c}_{i}$ represents the reference frames, camera-time encodings, and temporal-context conditions, and $w(\tau)$ is the timestep-dependent loss weight. Each training sample supervises the flow for a single $\tau$ and multi-step updates are avoided at training.
During inference, given the input latent $\mathbf{z}_{i}^{\mathrm{init}}$, 
we sample four timesteps from $\tau=1\rightarrow0$, predict velocities for those $\tau$'s and apply Euler integration steps to obtain the final latent which is then decoded by the VAE decoder.

\myheading{Geometric Multi-Reference Conditioning.}
Exploiting source imagery to guide view synthesis is common in diffusion-based NVS~\citep{wu2025difix,lin2026vista4d,cao2026freeorbit4d,wang2025freevs}, because these reference images act as a direct source for appearance transfer to the target view. 
Video models often use all source frames as reference via joint-attention to process source and reference tokens together across the DiT layers. However, using all frames as reference makes it harder for the model to find relevant tokens for a specific frame, hinders appearance transfer. Furthermore, the compute cost of joint self-attention increases quadratically with token count.

We tackle the first issue with a \textit{reference frame selection strategy} that leverages geometric cues available in the precomputed 4D reconstruction. Specifically, we introduce a relevance score based on co-visibility of image pairs. 
The relevance of the $j$-th reference frame to the $i$-th target frame is defined as the number of 3D points in the $j$-th frame's pointcloud visible in the $i$-th view. These relevance scores are computed via point rendering and z-buffering steps during the initial scene reconstruction phase, and thus the rankings are precomputed before training and inference. 

To efficiently handle multiple reference frames, the tokens from the most relevant (\textit{top-1}) reference frame are added to joint self-attention and directly fused with source tokens, providing the model access to relevant appearance tokens. The remaining reference tokens are fused via cross-attention that allows adding many more tokens than would be possible with self-attention for a fixed compute budget.
We obtain reference latents with the frozen VAE and map them into the target token space $\mathbf{F}_{j}=\mathcal{P}_{\theta}(\mathcal{E}(\mathbf{I}_{j}^{}))$, with $\mathcal{P}_{\theta}$ the 
shared trainable patch embedder.
The reference tokens are stacked into a matrix $\mathbf{F}$. The reference tokens supply keys and values via trainable KV projections, whereas the input tokens supply the queries.
Given matrix $\mathbf{X}\in\mathbb{R}^{N_p\times d}$ denoting the target features of $N_p$ $d$-dimensional tokens, we compute the feature update as follows (for each DiT block), $d_k$ being the dimension of the key space.
\begin{equation} 
\begin{aligned} 
\operatorname{softmax}\!\left( \frac{ \mathbf{Q}_{} \mathbf{K}^{\top} }{\sqrt{d_k}} \right) \mathbf{V}; \quad
\mathbf{Q} =\mathbf{X}\mathbf{W}_{Q}, \quad \mathbf{K} =\mathbf{F}\mathbf{W}_{K}, \quad \mathbf{V} =\mathbf{F}\mathbf{W}_{V}
\end{aligned}. 
\end{equation}
Here, $\mathbf{W}_{Q}, \mathbf{W}_{K}, \mathbf{W}_{V}$ denote Q, K, V weight matrices for cross attention layers. 
We fine-tune $\mathbf{W}_{Q}$ from the pretrained weights, while zero-initializing and learning $\mathbf{W}_{K}$ and $\mathbf{W}_{V}$ for reference latents. We also use PRoPE~\citep{li2026cameras} to encode relative pose between the target and reference views.

\myheading{Relative Camera-Time Conditioning.}
Video diffusion models (VDMs)~\citep{lin2026vista4d,yang2026neoverse,vuong2026fixanything,yu2025trajectorycrafter} process ordered sequences, use camera pose embeddings, and video VAEs, and thus learn temporal priors. In contrast, image diffusion models use independent conditioning per frame, and are unable to learn strong temporal priors.
When a moving vehicle is seen in successive reference frames at different positions, the image models fail to treat it as a unique object, thus leading to ghosting and object duplication in the generated output.

To address this issue, we introduce relative camera and time embeddings to provide additional spatiotemporal context to the model, namely, (1) relative camera embeddings to encode each frame's camera pose in the target camera's coordinates, and (2) relative time embeddings to encode its signed capture-time offset relative to the target frame. \textit{This allows the enhancer to fuse multi-frame evidence while reasoning about both viewpoint and scene dynamics -- a behavior that existing image diffusion NVS methods do not explicitly model}.
We express the reference camera rays in the target camera's coordinate frame. For the $j$-th reference, the relative pose is
$(\mathbf{T}_{i}^{\prime})^{-1}\mathbf{T}_{j}^{}$,
with relative rotation $\mathbf{R}_{ij}$ and translation $\mathbf{t}_{ij}$.
For a pixel with homogeneous coordinates $\bar{\mathbf{u}}$, the 6D Pl\"ucker ray $\mathbf{r}_{ij}$, and relative camera embedding $\mathbf{X}_{ij}^{C}$ is computed as follows:
\begin{equation}
\mathbf{d}_{ij}(\mathbf{u})
=
\mathbf{R}_{ij}
\frac{\mathbf{K}_{j}^{-1}\bar{\mathbf{u}}}
{\|\mathbf{K}_{j}^{-1}\bar{\mathbf{u}}\|_{2}},
\quad
\mathbf{r}_{ij}(\mathbf{u})
=
\begin{bmatrix}
\mathbf{t}_{ij}\!\times\!\mathbf{d}_{ij}(\mathbf{u})\\
\mathbf{d}_{ij}(\mathbf{u})
\end{bmatrix},
\quad
\mathbf{X}_{ij}^{C}
=
\mathbf{W}_{C}\!\left(
\begin{bmatrix}\{\mathbf{r}_{ij}(\mathbf{u})\}_{\mathbf{u}\in p}\end{bmatrix}
\right).
\end{equation} 
The six-dimensional Pl\"ucker rays of all pixels $\mathbf{u}\in p$ are concatenated into a vector in $\mathbb{R}^{6|p|}$ and projected by $\mathbf{W}_{C}^{\ell}\in\mathbb{R}^{d\times 6|p|}$ into one $d$-dimensional camera token. Applying this operation to all $N_p$ image patches yields $\mathbf{X}_{ij}^{C}\in\mathbb{R}^{N_p\times d}$, matching the resolution and feature dimension of the DiT token sequence. These rays encode camera baselines and viewing directions in a shared frame. We flatten the rays within each image patch and map them to the DiT feature dimension through learned linear projections. Target tokens and the highest-ranked reference receive these embeddings before self-attention in each block, while the remaining references receive them before KV projection.

To encode relative time, we compute the signed temporal offset
$\Delta t_{j\rightarrow i}=t_{j}^{s}-t_{i}^{t}$,
where $t_{j}^{s}$ and $t_{i}^{t}$ are the reference and target frame timestamps and encode this offset using Fourier features:
\begin{equation}
\mathbf{X}_{ij}^{T}
=
\mathbf{W}_{T}\!\left(
\begin{bmatrix}
\cos(\boldsymbol{\omega_k}\Delta t_{j\rightarrow i})\\
\sin(\boldsymbol{\omega_k}\Delta t_{j\rightarrow i})
\end{bmatrix}
\right),\\~
\omega_k
=
\exp\!\left(-\frac{k\log 10^4}{K_{\mathrm{time}}-1}\right), \\
k\in \left[0,K_{\mathrm{time}}\right).
\end{equation}
where $K_{\mathrm{time}}$ is the number of log-spaced Fourier frequencies and
$\mathbf{W}_{T}$ is a learned linear projection.
The resulting $d$-dimensional time embedding is broadcast across the $N_p$ patch tokens of the $j$-th reference, yielding
$\mathbf{X}_{ij}^{T}\in\mathbb{R}^{N_p\times d}$.
We add each $\mathbf{X}_{ij}^{T}$ and $\mathbf{X}_{ij}^{C}$ both to the patch token features for the top-$1$ which are passed into the joint self-attention layers as well as to the patch token features for the top-$k$ references which are passed into the key--value projectors for the cross-attention layers. 
\section{Experimental Evaluation}
\label{sec:experiments}

We evaluate DrivENVS in three settings. In the \textsc{Lateral Shift} setting, we generate videos from virtual camera positions obtained by shifting the source camera trajectory sideways. Specifically, we test six cases, where the virtual camera is moved 1 and 2~meters, to the left, right, and upward. In \textsc{Stereo Shift}, given calibrated stereo camera video, we evaluate our ability to generate one video from the other. In \textsc{Side-View Synthesis}, we evaluate side-facing camera videos generated from front-facing ones, with low overlap between source and target camera FoVs due to rotation.



\myheading{Metrics.}
We evaluate \textsc{Lateral Shift} in terms of generative metrics (FID, KID) to compare distributions of generated and real video frames, and FVD to compare videos, as ground truth is unavailable. We also use VBench to assess temporal-consistency~\citep{huang2025vbench}. For \textsc{Stereo Shift} and \textsc{Side-View Synthesis}, aligned ground truth frames are available and used to obtain reconstructive metrics (PSNR, SSIM, LPIPS). See Appendix~\ref{app:sec:evaluation_metrics}. for more details

\myheading{Datasets and Training.} We evaluate on the nuScenes~\citep{caesar2020nuscenes}, Waymo~\citep{sun2020scalability}, and Argoverse~2~\citep{wilson2023argoverse} datasets, where the sequences (downsampled to 10 Hz) have 200, 150, and 75 frames respectively, with resolution $1024\times576$, $960\times640$, and $960\times540$ pixels, respectively.
For all three datasets, we used 850 scenes for training and 150 scenes for testing.   See Appendix for more details on data curation~\ref{sec:app:sec:4drecon} and training procedures~\ref{app:sec:training_procedure}



\begin{table*}[t]
\centering
\scriptsize
\setlength{\tabcolsep}{3pt}
\renewcommand{\arraystretch}{1.15}
\begin{tabular}{c l | c c c c | c c c c}
\toprule

\multirow{2}{*}{\begin{tabular}[c]{@{}c@{}}\textbf{Translation}\end{tabular}} & \multirow{2}{*}{\textbf{Method}} & \multicolumn{4}{c|}{\textbf{NuScenes}} & \multicolumn{4}{c}{\textbf{Waymo }} \\
\cmidrule(lr){3-6} \cmidrule(lr){7-10}
& & FID $\downarrow$ & KID $\downarrow$ & FVD $\downarrow$ & Motion $\uparrow$ & FID $\downarrow$ & KID $\downarrow$ & FVD $\downarrow$ & Motion $\uparrow$ \\
\midrule
\multirow{3}{*}{\begin{tabular}[c]{@{}c@{}}None\\(0 m.)\end{tabular}} 
& Difix3D                & 1.472 & 0.0077 & 57.556 & 95.122 & 0.892 & \textbf{0.0062} & 48.179 & 95.899 \\
& Harmonizer              & 3.412 & \textbf{0.0075} & 86.445 & 96.717 & 2.580 & 0.0063 & 69.431 & 96.623 \\
& Ours           & \textbf{1.239} & \textbf{0.0075} & \textbf{20.803} & \textbf{98.491} & \textbf{0.772} & \textbf{0.0062} & \textbf{13.282} & \textbf{98.699} \\
\midrule
\multirow{3}{*}{\begin{tabular}[c]{@{}c@{}}L, R, U\\(1 m.)\end{tabular}} 
& Difix3D                & \textbf{4.934} & 0.0058 & 132.731 & 95.043 & \textbf{4.850} & \textbf{0.0058} & 96.617 & 95.626 \\
& Harmonizer              & 5.321 & \textbf{0.0054} & 139.622 & 96.691 & 5.876 & 0.0061 & 127.068 & 97.441 \\
& Ours           & 6.020 & 0.0058 & \textbf{106.489} & \textbf{98.216} & 5.401 & 0.0063 & \textbf{77.961} & \textbf{98.428} \\
\midrule
\multirow{3}{*}{\begin{tabular}[c]{@{}c@{}}L, R, U\\(2 m.)\end{tabular}} 
& Difix3D                & \textbf{8.642} & 0.0050 & 255.994 & 95.034  & \textbf{8.659} & \textbf{0.0025} & 196.433 & 95.531 \\
& Harmonizer              & 9.784 & \textbf{0.0039} & 256.448 & 97.944 & 10.037 & 0.0030 & 239.721 & 97.402 \\
& Ours           & 11.898 & 0.0078 & \textbf{186.106} & \textbf{98.121} & 9.937 & 0.0071 & \textbf{150.522} & \textbf{98.303} \\
\bottomrule
\end{tabular}
\caption{\textsc{\bf Lateral Shift Results.} Quality metrics for videos rendered from camera trajectories obtained by shifting the ego trajectory left (L), right (R), and up (U), by 0, 1 and 2 meters. Our method outperforms the baselines on two datasets by a wide margin on FVD and temporal metrics, and~\textsc{DiFix} has the best overall FID.}
\label{tab:virtual_translation}
\vspace{-2mm}
\end{table*}
\begin{figure}[t]
    \centering
    \begin{subfigure}[b]{0.233\textwidth}
        \centering
        \includegraphics[width=\textwidth]{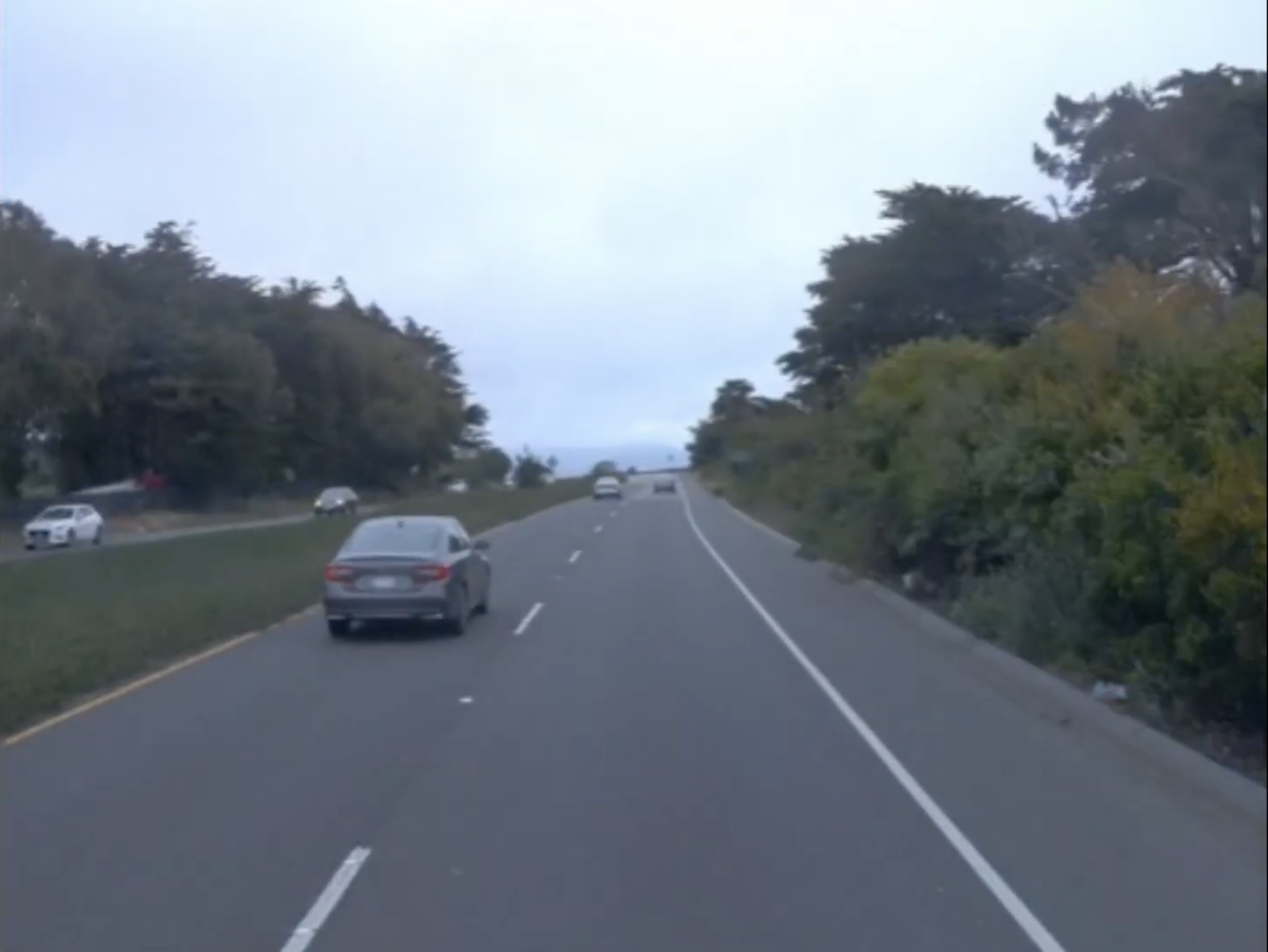}
        \label{fig:sub1}
    \end{subfigure}
    \begin{subfigure}[b]{0.233\textwidth}
        \centering
        \includegraphics[width=\textwidth]{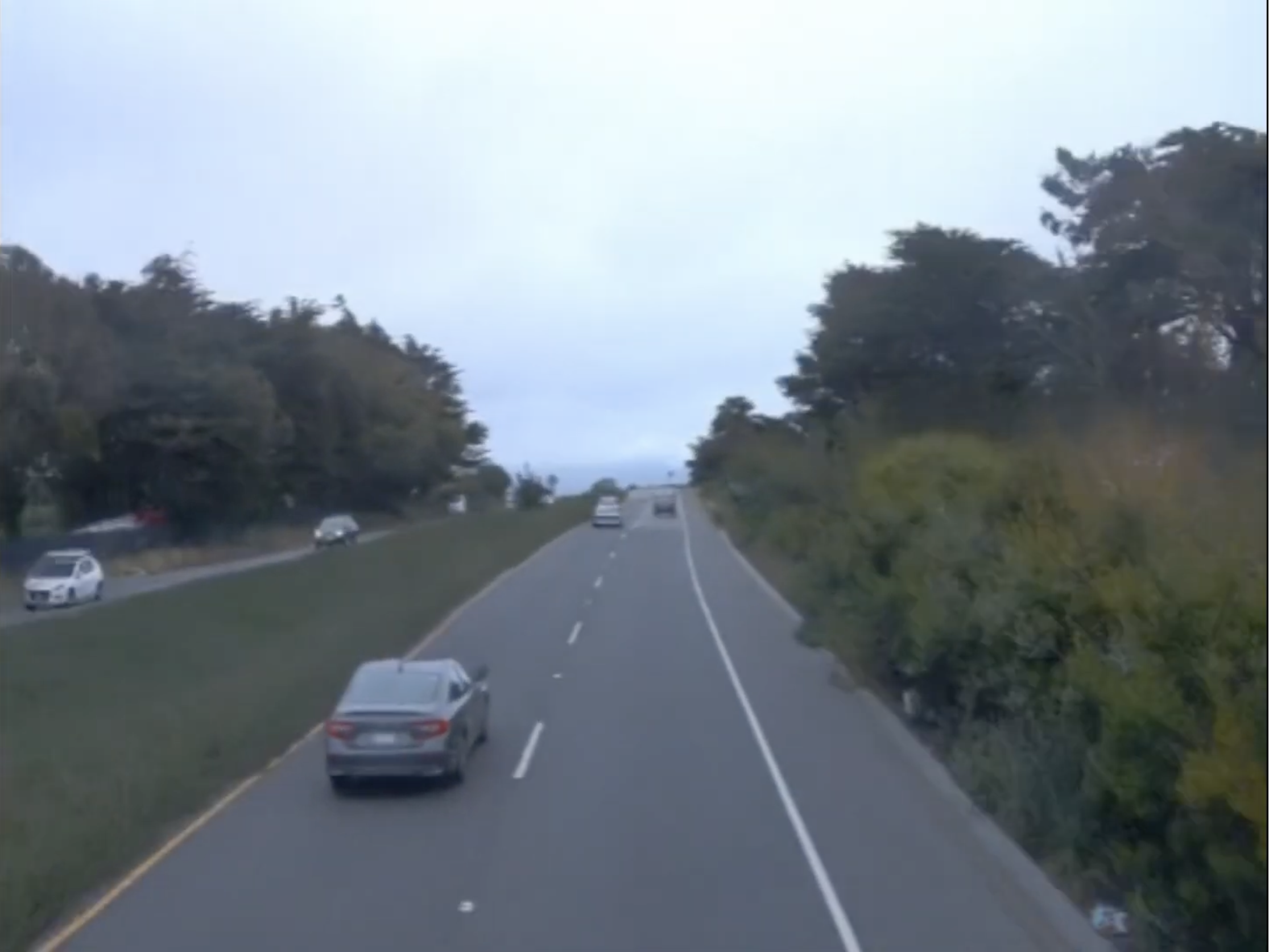}
        \label{fig:sub2}
    \end{subfigure}
    \hfill
    \begin{subfigure}[b]{0.233\textwidth}
        \centering
        \includegraphics[width=\textwidth]{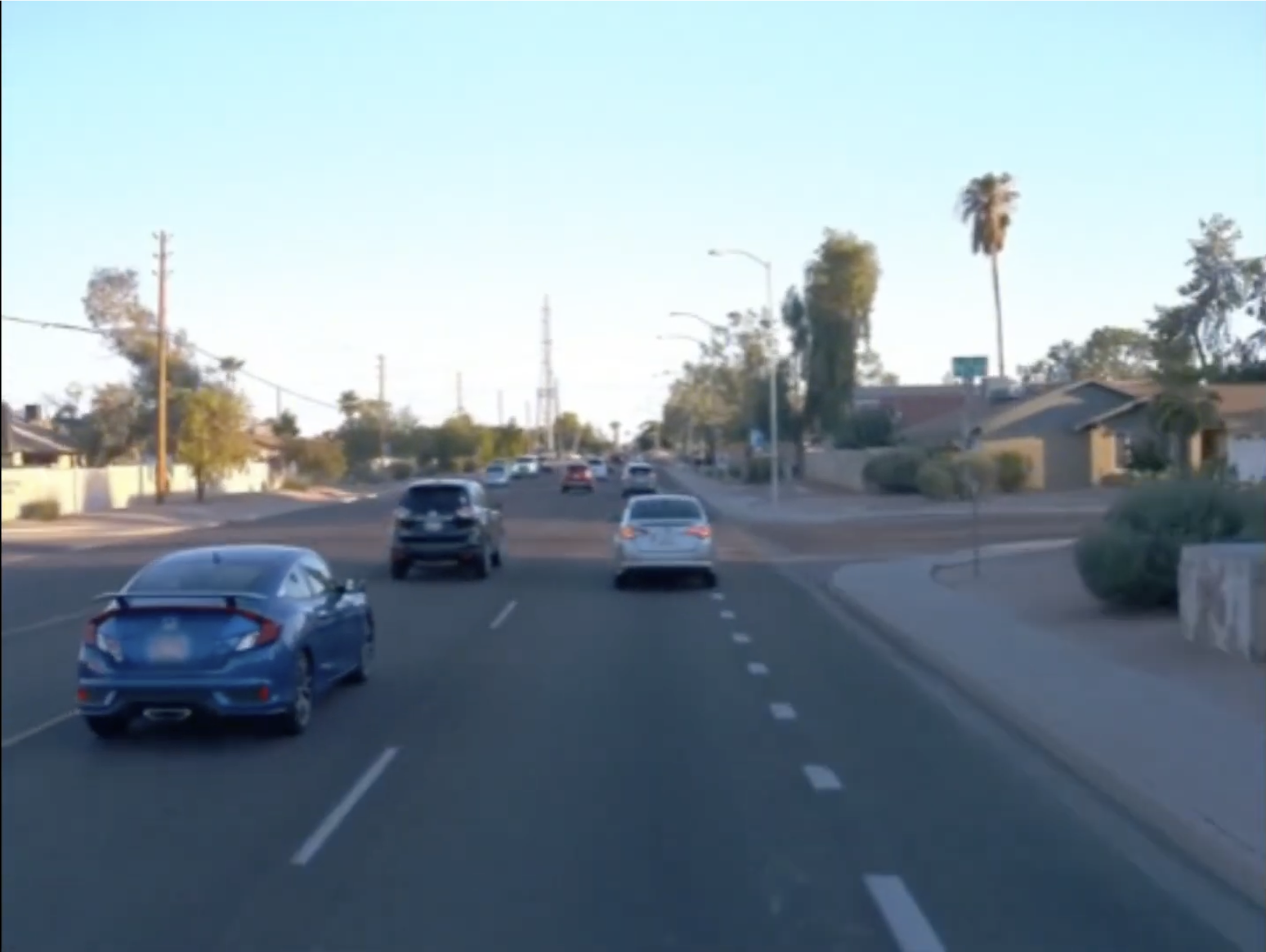}
        \label{fig:sub3}
    \end{subfigure}
    \begin{subfigure}[b]{0.233\textwidth}
        \centering
        \includegraphics[width=\textwidth]{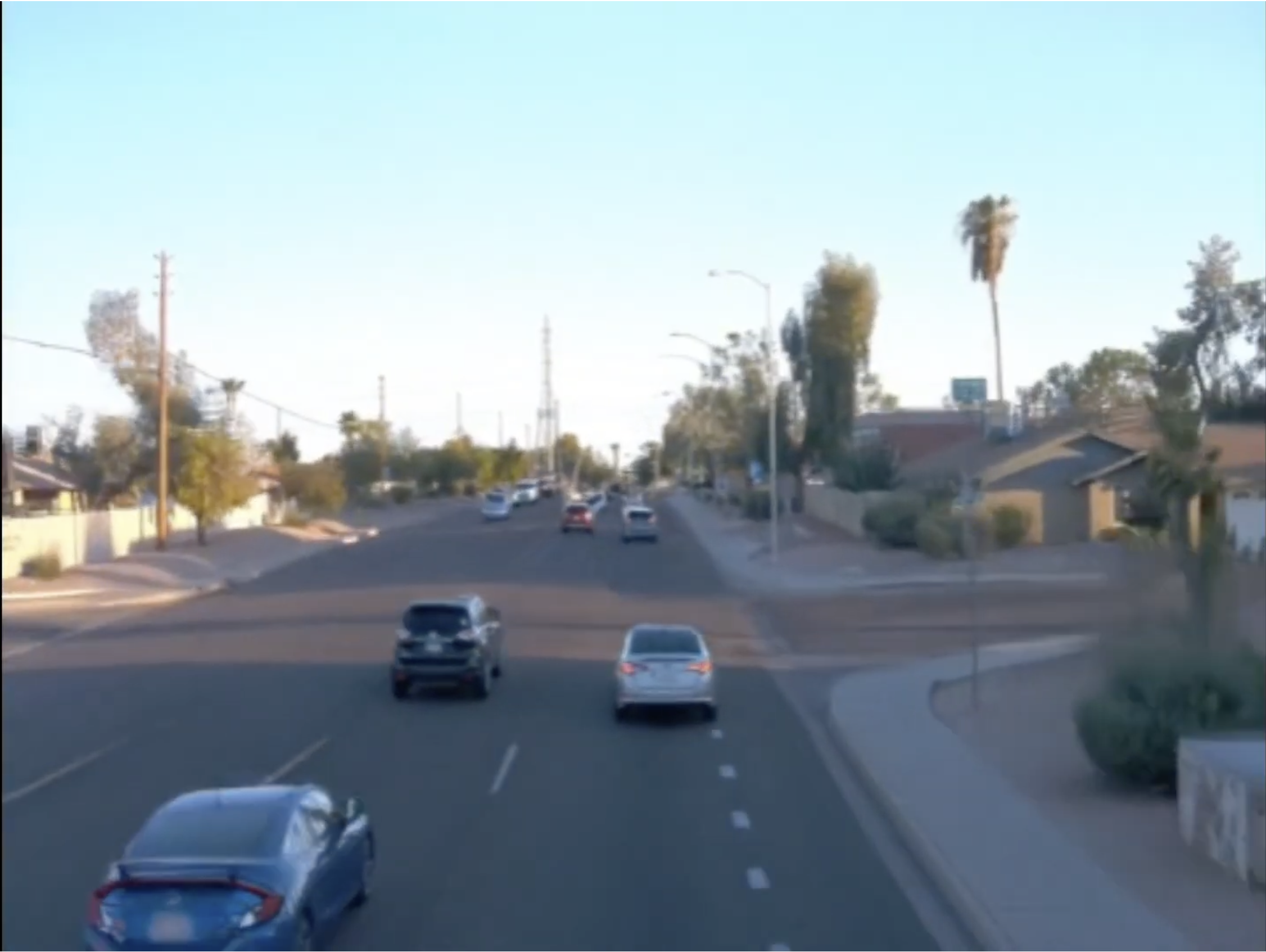}
        \label{fig:sub4}
    \end{subfigure}\\
    \vspace{-4mm}
    \scriptsize{Source Frame} \hspace{2cm} \scriptsize{Shift Up (2 m.)} \hspace{2cm} \scriptsize{Source Frame} \hspace{2cm} \scriptsize{Shift Up (2 m.)}\\
    \begin{subfigure}[b]{0.233\textwidth}
        \centering
        \includegraphics[width=\textwidth]{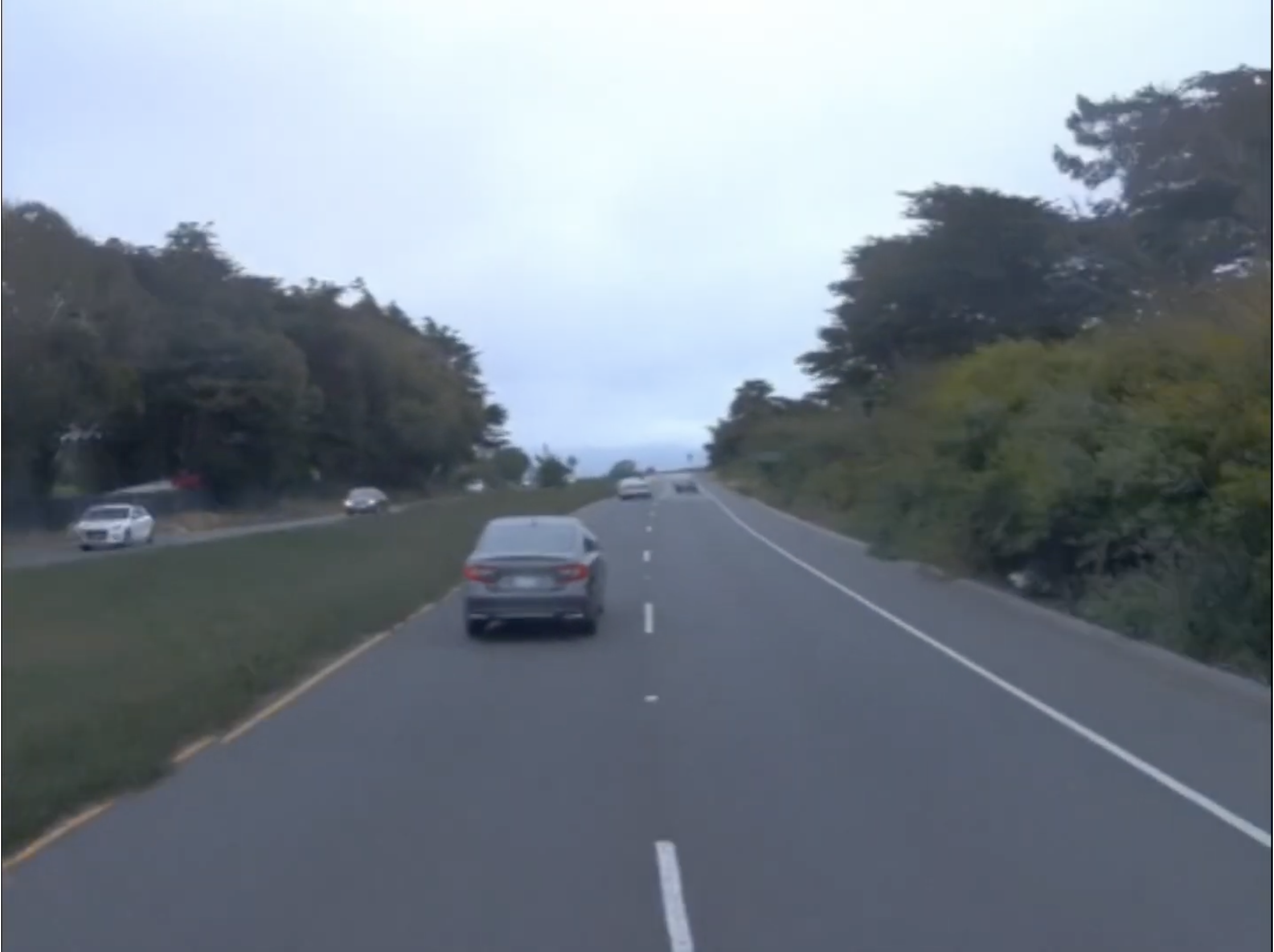}
        \label{fig:sub1}
    \end{subfigure}
    \begin{subfigure}[b]{0.233\textwidth}
        \centering
        \includegraphics[width=\textwidth]{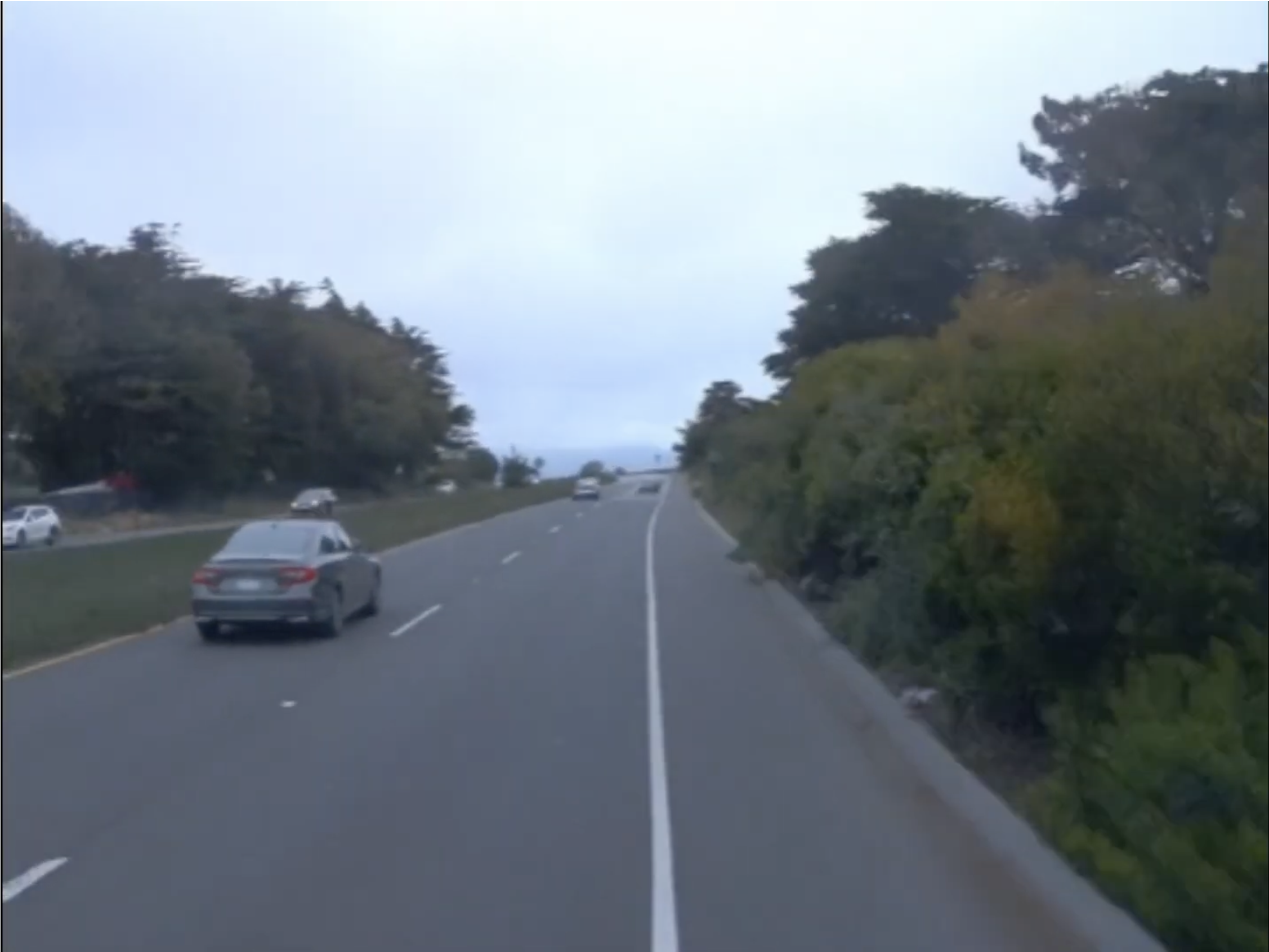}
        \label{fig:sub2}
    \end{subfigure}
    \hfill \hfill
    \begin{subfigure}[b]{0.233\textwidth}
        \centering
        \includegraphics[width=\textwidth]{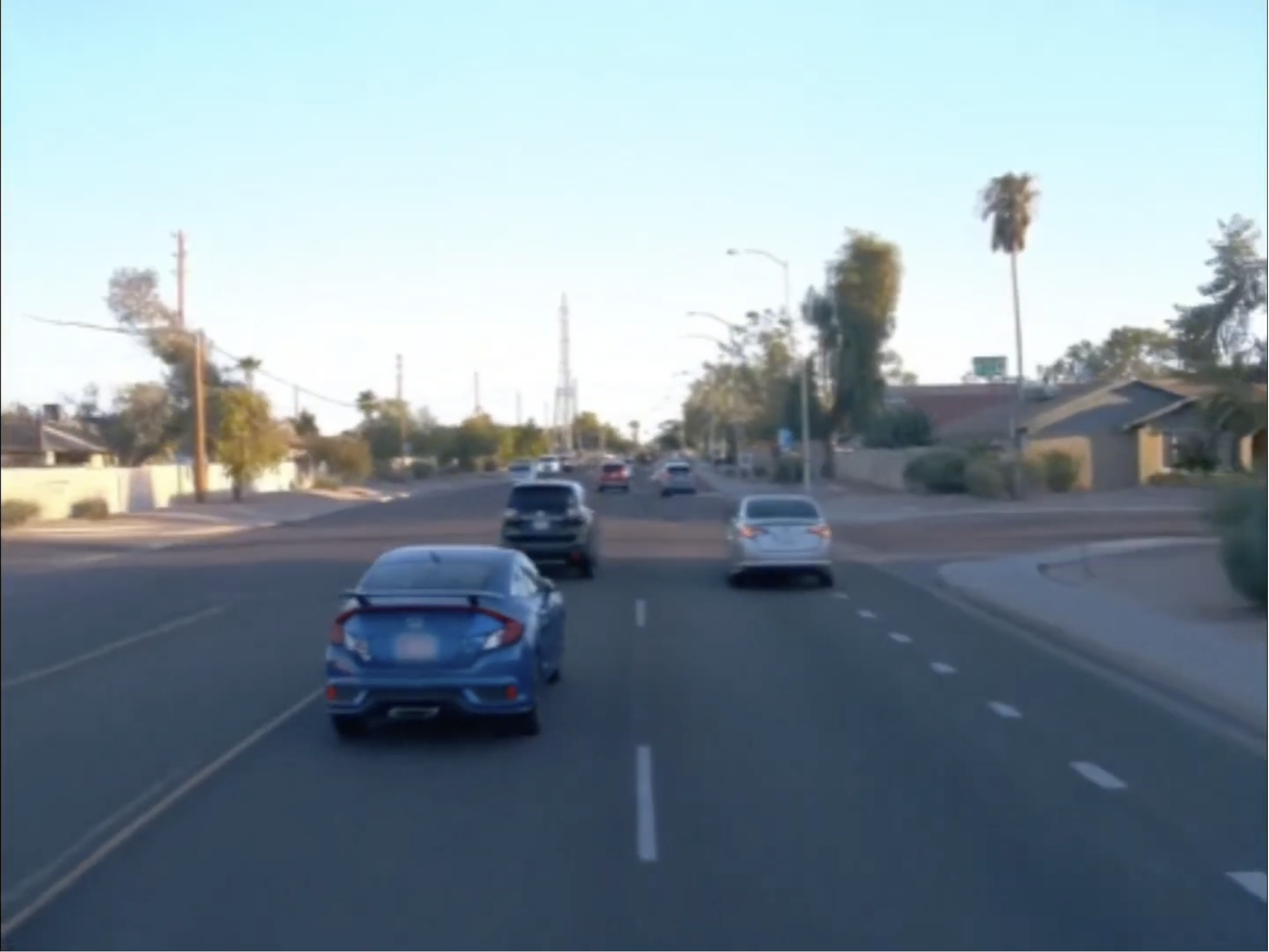}
        \label{fig:sub3}
    \end{subfigure}
    \begin{subfigure}[b]{0.233\textwidth}
        \centering
        \includegraphics[width=\textwidth]{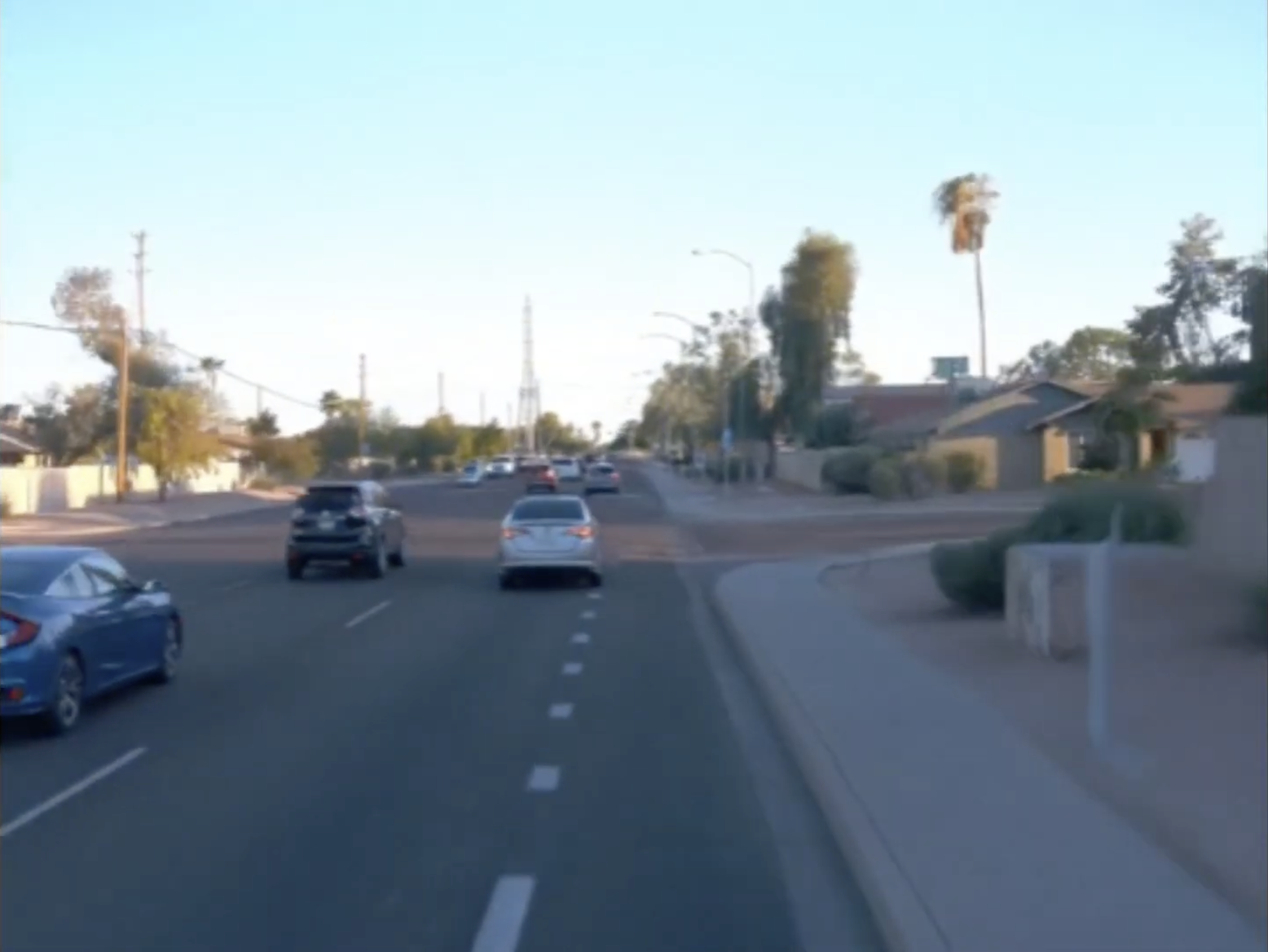}
        \label{fig:sub3}
    \end{subfigure}\\
    \vspace{-3mm}
    \scriptsize{Shift Left (2 m.)} \hspace{1.75cm} \scriptsize{Shift Right (2 m.)} \hspace{2cm} \scriptsize{Shift Left (2 m.)} \hspace{1.75cm} \scriptsize{Shift Right (2 m.)}\\
    \caption{\textsc{\bf Results (Waymo)}: Novel views rendered after shifting the source camera path in three directions.}
    \label{fig:fig-compare}
    \vspace{-4mm}
\end{figure}
\begin{table*}[t]
\centering

\begin{minipage}[t]{0.49\textwidth}
\vspace{0pt}
\centering
\setlength{\tabcolsep}{1pt}
\renewcommand{\arraystretch}{1.15}
\resizebox{\linewidth}{!}{%
\begin{tabular}{l | c c c | c c c}
\toprule
\multirow{2}{*}{\textbf{Method}}
& \multicolumn{3}{c|}{\textbf{Left $\rightarrow$ Right}}
& \multicolumn{3}{c}{\textbf{Right $\rightarrow$ Left}} \\
\cmidrule(lr){2-4} \cmidrule(lr){5-7}
& PSNR $\uparrow$ & SSIM $\uparrow$ & LPIPS $\downarrow$
& PSNR $\uparrow$ & SSIM $\uparrow$ & LPIPS $\downarrow$ \\
\midrule
Difix3D
& 25.2681 & 0.8163 & 0.1597
& 25.3124 & 0.8160 & 0.1584 \\
Harmonizer
& 24.7783 & 0.8128 & 0.1788
& 24.8514 & 0.8136 & 0.1765 \\
Ours
& \textbf{27.1940} & \textbf{0.8361} & \textbf{0.1427}
& \textbf{27.1939} & \textbf{0.8372} & \textbf{0.1429} \\
\bottomrule
\end{tabular}%
}
\caption{\textbf{Stereo Shift Results.} Ground truth-based accuracy metrics for stereo sequences (from Argoverse 2), where one sequence is generated from the other.}
\label{tab:argoverse2_reconstruction}
\vspace{-2mm}
\end{minipage}
\hfill
\begin{minipage}[t]{0.49\textwidth}
\vspace{0pt}
\centering
\setlength{\tabcolsep}{1pt}
\renewcommand{\arraystretch}{1.15}
\resizebox{\linewidth}{!}{%
\begin{tabular}{l | c c c | c c c}
\toprule
\multirow{2}{*}{\textbf{Method}}
& \multicolumn{3}{c|}{\textbf{Front $\rightarrow$ Right}}
& \multicolumn{3}{c}{\textbf{Front $\rightarrow$ Left}} \\
\cmidrule(lr){2-4} \cmidrule(lr){5-7}
& PSNR $\uparrow$ & SSIM $\uparrow$ & LPIPS $\downarrow$
& PSNR $\uparrow$ & SSIM $\uparrow$ & LPIPS $\downarrow$ \\
\midrule
Difix3D
& \textbf{18.3563} & 0.5546 & 0.5353
& \textbf{18.5171} & 0.5510 & 0.5229 \\
Harmonizer
& 18.0431 & 0.5448 & 0.5389
& 18.3622 & 0.5282 & 0.5423 \\
Ours
& 17.6523 & \textbf{0.6154} & \textbf{0.4136}
& 17.8557 & \textbf{0.6023} & \textbf{0.4227} \\
\bottomrule
\end{tabular}%
}
\caption{\textbf{Side-View Synthesis Results.} Accuracy metrics for front-right and front-left frames generated from the front camera frames on the nuScenes dataset.}
\label{tab:nuscenes_reconstruction}
\end{minipage}
\vspace{-2mm}
\end{table*}
\captionsetup[sub]{labelformat=empty}
\begin{figure}[t]
    \centering
    \footnotesize
    \begin{subfigure}[b]{0.245\textwidth}
        \centering
        \includegraphics[width=\textwidth]{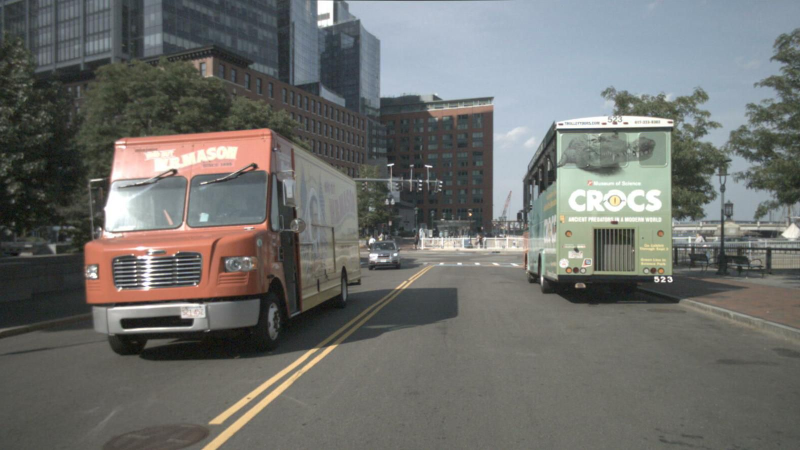}
    \end{subfigure}
    \hfill
    \begin{subfigure}[b]{0.245\textwidth}
        \centering
        \includegraphics[width=\textwidth]{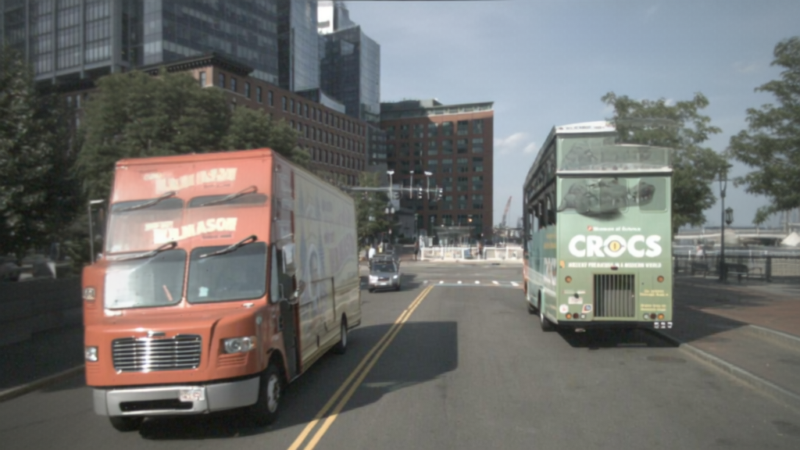}
    \end{subfigure}
    \hfill
    \begin{subfigure}[b]{0.245\textwidth}
        \centering
        \includegraphics[width=\textwidth]{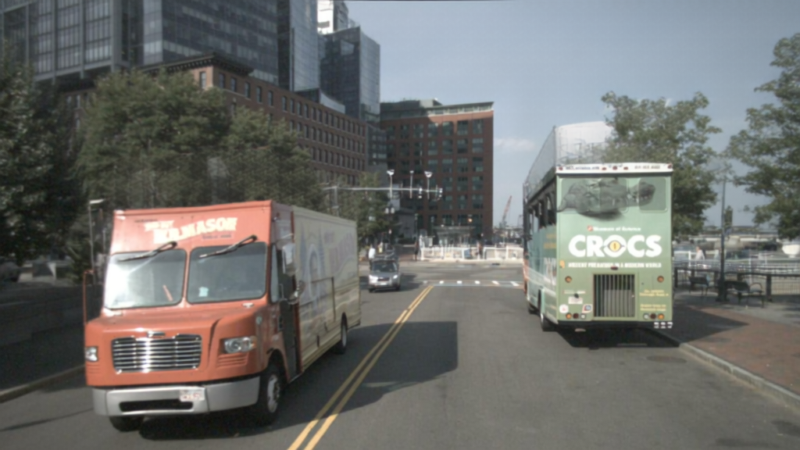}
    \end{subfigure}
    \hfill
    \begin{subfigure}[b]{0.245\textwidth}
        \centering
        \includegraphics[width=\textwidth]{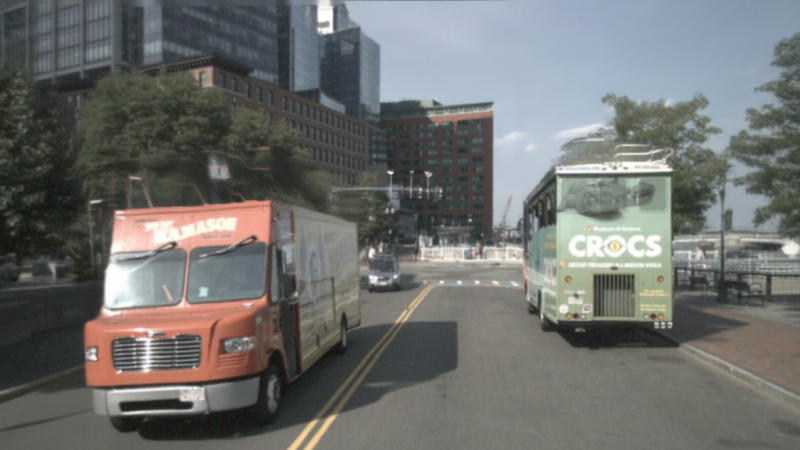}
    \end{subfigure}\\
    \vspace{1mm}
    \begin{subfigure}[b]{0.245\textwidth}
        \centering
        \includegraphics[width=\textwidth]{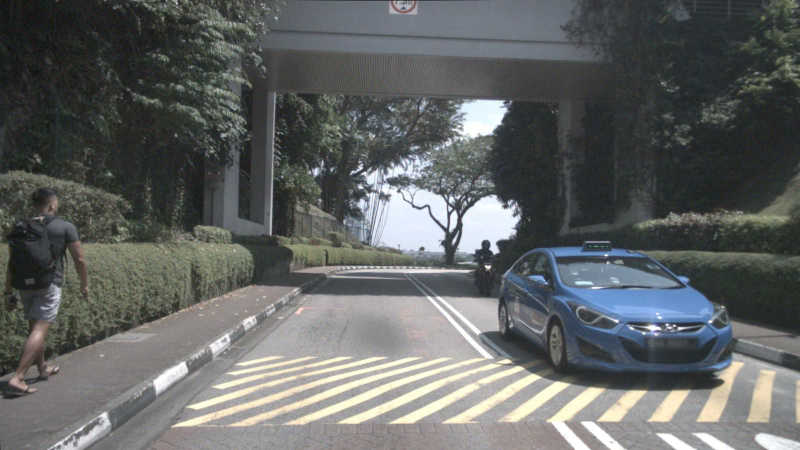}
    \end{subfigure}
    \hfill
    \begin{subfigure}[b]{0.245\textwidth}
        \centering
        \includegraphics[width=\textwidth]{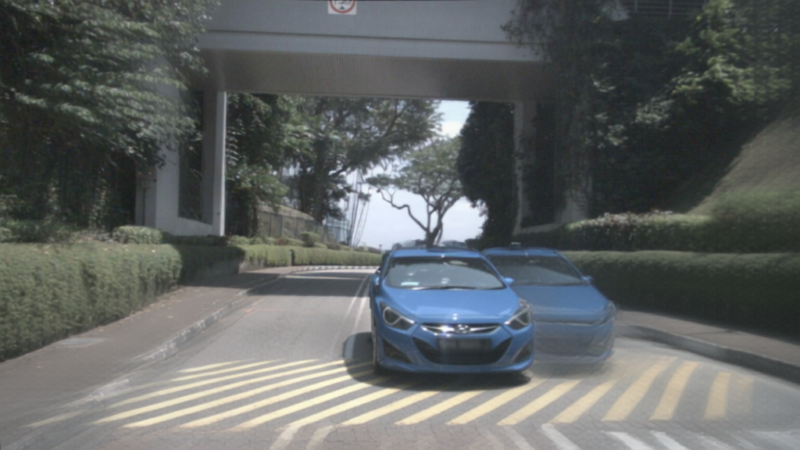}
    \end{subfigure}
    \hfill
    \begin{subfigure}[b]{0.245\textwidth}
        \centering
        \includegraphics[width=\textwidth]{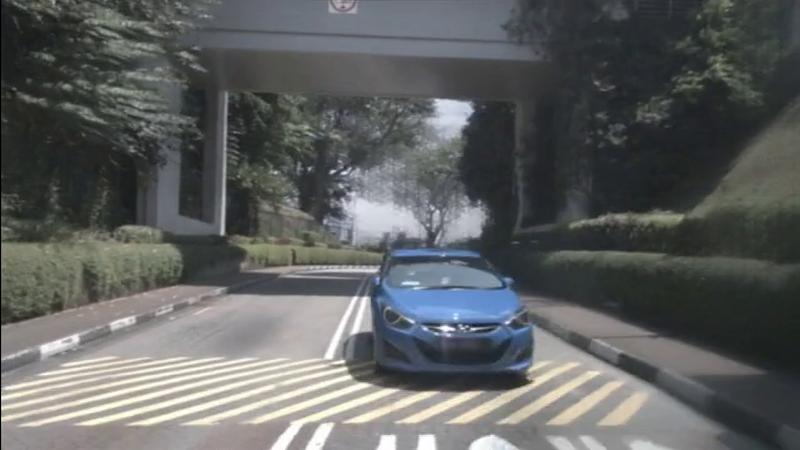}
    \end{subfigure}
    \hfill
    \begin{subfigure}[b]{0.245\textwidth}
        \centering
        \includegraphics[width=\textwidth]{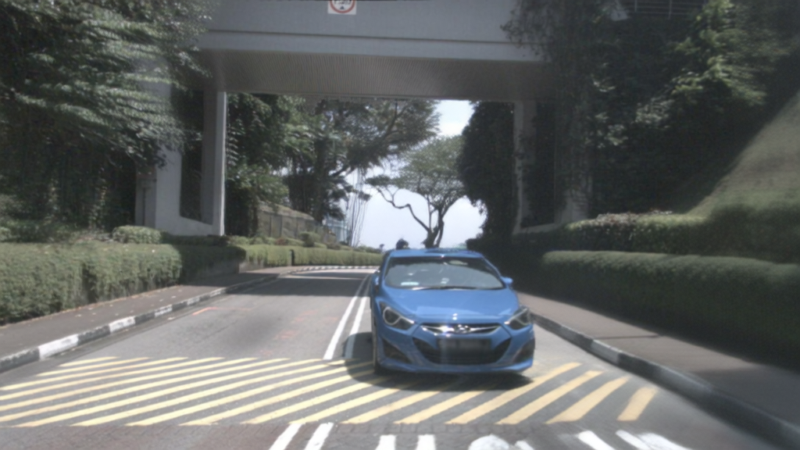}
    \end{subfigure}\\
    ~~~~~~~ Source Frame \hfill Difix3D \hfill Harmonizer \hfill DrivENVS (Ours)~~~~~~\\
    \caption{\textsc{\bf Results (nuScenes).} Comparison of DrivENVS with Difix3D and Harmonizer baselines with the camera shifted up 1 m. (row 1) and right 2 m. (row 2). Difix3D duplicates moving vehicles and distorts the road and sidewalk. Harmonizer produces ghosting artifacts above the bus (row 1) and blurry foliage (row 2).}
    \label{fig:fig-compare}
    \vspace{-7mm}
\end{figure}
\begin{figure*}[t]
\footnotesize
\centering

\begin{subfigure}[t]{0.30\textwidth}
\centering
\includegraphics[width=\linewidth,keepaspectratio]
{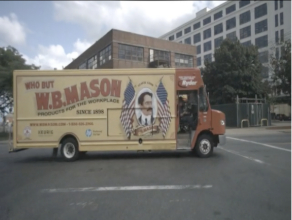}
\end{subfigure}
\hfill
\begin{subfigure}[t]{0.30\textwidth}
\centering
\includegraphics[width=\linewidth,keepaspectratio]
{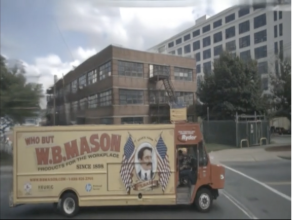}
\end{subfigure}
\hfill
\begin{subfigure}[t]{0.37\textwidth}
\centering
\includegraphics[width=\linewidth,keepaspectratio]
{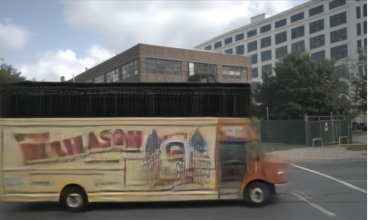}
\end{subfigure}

\vspace{1.5mm}

\begin{subfigure}[t]{0.30\textwidth}
\centering
\includegraphics[width=\linewidth,keepaspectratio]
{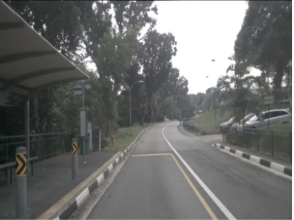}
\vspace{-4mm}
\subcaption*{Source Frame}
\end{subfigure}
\hfill
\begin{subfigure}[t]{0.30\textwidth}
\centering
\includegraphics[width=\linewidth,keepaspectratio]
{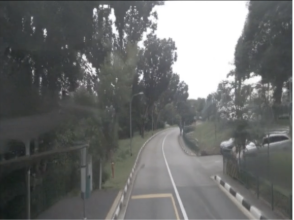}
\vspace{-4mm}
\subcaption*{{DrivENVS} (Ours)}
\end{subfigure}
\hfill
\begin{subfigure}[t]{0.37\textwidth}
\centering
\includegraphics[width=\linewidth,keepaspectratio]
{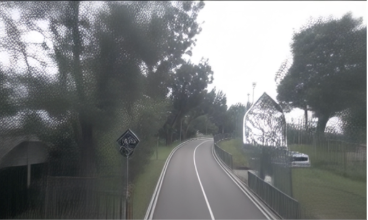}
\vspace{-2.5mm}
\subcaption*{{{NeoVerse}}}
\end{subfigure}

\vspace{-3mm}
\caption{\textsc{\bf Comparison with NeoVerse.}
Qualitative results under a \(2\,\mathrm{m}\) upward camera shift.
\textsc{DriveENVS} preserves source-scene geometry, vehicle identities, and road layout, whereas \textsc{NeoVerse} produces visually plausible views but alters vehicle appearance and introduces structural changes to the road scene.}
\label{fig:fig-compare-neoverse}
\vspace{-4mm}
\end{figure*}

\begin{table*}[t]
\centering

\begin{minipage}[t]{0.40\textwidth}
\vspace{0pt}
\centering
\scriptsize
\setlength{\tabcolsep}{2.5pt}
\renewcommand{\arraystretch}{1.15}

\resizebox{\linewidth}{!}{%
\begin{tabular}{l c c c c}
\toprule
& \multicolumn{2}{c}{\textbf{Quality}}
& \multicolumn{2}{c}{\textbf{Resources}} \\
\cmidrule(lr){2-3}\cmidrule(lr){4-5}
\textbf{Method}
& \textbf{FID}$\downarrow$
& \textbf{FVD}$\downarrow$
& \begin{tabular}[c]{@{}c@{}}\textbf{Training}\\\textbf{Resources}\end{tabular}
& \begin{tabular}[c]{@{}c@{}}\textbf{Inference}\\\textbf{Memory}$\downarrow$\end{tabular} \\
\midrule
NeoVerse
& 40.41
& 312.38
& 32 GPUs / 5 days
& 88\,GB \\

\textbf{Ours}
& \textbf{13.85}
& \textbf{206.88}
& \textbf{4 GPUs / 4 days}
& \textbf{20\,GB} \\
\bottomrule
\end{tabular}%
}

\vspace{-2mm}
\captionof{table}{{\bf Performance comparison} of our method vs. the pretrained models from NeoVerse on the nuScenes dataset (81 frames setting) for the 2 meter lateral camera shift.}
\label{tab:neoverse_comparison}
\end{minipage}
\hfill
\begin{minipage}[t]{0.58\textwidth}

\centering
    \color{black}
    \captionsetup{
        labelfont={color=black},
        textfont={color=black}
    }
    \arrayrulecolor{black}
    \small
    \setlength{\tabcolsep}{4pt}
    \renewcommand{\arraystretch}{1.12}
    \resizebox{\linewidth}{!}{%
    \begin{tabular}{llcrrrr}
        \toprule
        \textbf{Method} & \textbf{Backbone} & \textbf{Type}
        & \textbf{FID}$\downarrow$ & \textbf{FVD}$\downarrow$
        & \textbf{FPS}$\uparrow$
        & \shortstack{\textbf{Inf. memory} \\\textbf{(GB)}$\downarrow$} \\
        \midrule
        NeoVerse
        & Wan2.1-T2V-14B & VDM
        & 27.54 & 249.46 & 6.75 & 88.2 \\
        StreetCrafter
        & Vista (SVD-based) & VDM
        & 28.03 & 274.26 & 14.21 & 19.6 \\
        ReCamMaster
        & Wan2.1-T2V-1.3B & VDM
        &231.02&1332.09 & 26.34 & 16.8 \\
        \textbf{DrivENVS}
        & Cosmos-Predict2-T2I-2B & IDM
        & 12.49 & 179.45 & 3.66 & 8.1 \\
        \bottomrule
    \end{tabular}%
    }
    \arrayrulecolor{black}
    \caption{\textbf{Comparison with VDM baselines on Waymo.}
    All methods are evaluated on 81-frame sequences at
    $560\times360$ resolution with 2\,m left/right/up shifts.
    VDM and IDM denote video and image diffusion models.
    FPS denotes frames per second.}
    \label{tab:vdm_baselines}

\end{minipage}
\vspace{-3.5mm}

\end{table*}

\begin{table*}[t]
    \centering
    \arrayrulecolor{black}

    \begin{minipage}[t]{0.58\textwidth}
        \vspace{0pt}
        \centering
        \color{black}
        \scriptsize
        \setlength{\tabcolsep}{1.5pt}
        \renewcommand{\arraystretch}{1.15}
        \captionsetup{
            labelfont={color=black},
            textfont={color=black}
        }

        \resizebox{\linewidth}{!}{%
        \begin{tabular}{c|ccccc|cccc}
            \toprule
            \multirow{2}{*}{\textbf{\#}}
            & \multicolumn{5}{c|}{\textbf{Ablation Components}}
            & \multicolumn{4}{c}{\textbf{Metrics}} \\
            \cmidrule(lr){2-6}\cmidrule(lr){7-10}
            & \shortstack{\textit{Time}\\\textit{(Fourier)}}
            & \shortstack{\textit{Camera}\\\textit{(Pl\"ucker)}}
            & \shortstack{\textit{Top-8}\\\textit{Reference}}
            & \shortstack{\textit{Top-1}\\\textit{Reference}}
            & \shortstack{\textit{Temporal}\\\textit{Fine-tuning}}
            & \textbf{FID}$\downarrow$
            & \textbf{KID}$\downarrow$
            & \textbf{FVD}$\downarrow$
            & \textbf{Motion}$\uparrow$ \\
            \midrule
            (1) & $\checkmark$ & $\checkmark$ & $\checkmark$ & $\checkmark$ &
                & \textbf{9.26} & 0.0072 & 220.46 & 98.07 \\
            (2) & & & & $\checkmark$ & $\checkmark$
                & 11.34 & 0.0093 & 178.65 & 98.13 \\
            (3) & $\checkmark$ & $\checkmark$ & $\checkmark$ & & $\checkmark$
                & 12.12 & 0.0113 & 189.46 & 98.11 \\
            (4) & & & $\checkmark$ & $\checkmark$ & $\checkmark$
                & 10.97 & 0.0092 & 167.49 & 98.12 \\
            (5) & $\checkmark$ & & $\checkmark$ & $\checkmark$ & $\checkmark$
                & 10.77 & 0.0082 & 164.22 & 98.12 \\
            (6) & & $\checkmark$ & $\checkmark$ & $\checkmark$ & $\checkmark$
                & 10.61 & 0.0079 & 163.42 & 98.13 \\
            (7) & $\checkmark$ & $\checkmark$ & $\checkmark$ & $\checkmark$ & $\checkmark$
                & 9.94 & \textbf{0.0071} & \textbf{150.52} & \textbf{98.30} \\
            \bottomrule
        \end{tabular}%
        }

        \captionof{table}{\textbf{Effects of ablating}
        parts of our model on metrics.}
        \label{tab:ablation_study}
    \end{minipage}\hfill%
    \begin{minipage}[t]{0.40\textwidth}
        \vspace{0pt}
        \centering
        \color{black}
        \arrayrulecolor{black}
        \scriptsize
        \setlength{\tabcolsep}{1.25pt}
        \renewcommand{\arraystretch}{1.25}
        \captionsetup{
            labelfont={color=black},
            textfont={color=black}
        }

        \resizebox{0.8\linewidth}{!}{%
        \begin{tabular}{l|rrr}
            \toprule
            $\tau_{\mathrm{mot}}$ (m)
            & \textbf{FID}$\downarrow$
            & \textbf{KID}$\downarrow$
            & \textbf{FVD}$\downarrow$ \\
            \midrule
            1.0
            & 10.532 & 0.0084 & 157.896 \\
            2.0 (default)
            & \textbf{9.937} & \textbf{0.0071} & \textbf{150.522} \\
            4.0
            & 10.184 & 0.0072 & 152.473 \\
            \bottomrule
        \end{tabular}%
        }

        \captionof{table}{\textbf{Sensitivity to the motion threshold.}
        We vary the BEV-centroid-deviation threshold on Waymo
        with 2\,m camera shifts.}
        \label{tab:motion_threshold}
    \end{minipage}
    \arrayrulecolor{black}
\end{table*}

\begin{table*}
\centering

\begin{minipage}[t]{0.45\textwidth}
\vspace{-5pt}
\centering
\resizebox{\linewidth}{!}{%
\begin{tabular}{c | c c c | c c c}
\toprule
\multirow{2}{*}{\makecell{\textbf{\# ref.}\\\textbf{frames}}}
& \multicolumn{3}{c|}{\textbf{Quality}}
& \multicolumn{3}{c}{\textbf{Memory / Speed}} \\
\cmidrule(lr){2-4}\cmidrule(lr){5-7}
& \textbf{FID} $\downarrow$
& \textbf{FVD} $\downarrow$
& \textbf{Motion} $\uparrow$
& Train
& Test
& Time (fps)\\

\midrule
1  & 10.93 & 173.20 & 98.12 & 44 GB& 9 GB & 1.67 \\
4  & \textbf{9.60} & 157.85 & 98.26 & 89 GB & 13 GB & 0.83 \\
8  & 9.94 & \textbf{150.52} & \textbf{98.30} & 137 GB& 20 GB & 0.63 \\
16 & 10.19 & 153.57 & 98.29 & 184 GB & 31 GB & 0.45 \\
\bottomrule
\end{tabular}%
}
\vspace{-2mm}
\caption{\bf Effect of ablating the number of reference frames on metrics, memory, and runtime.}
\label{tab:ablation:num_reference_images}
\end{minipage}
\hfill
\begin{minipage}[t]{0.54\textwidth}
\vspace{-5pt}
\centering
\resizebox{\linewidth}{!}{%
\begin{tabular}{l | c c c | c c c}
\toprule
\multirow{2}{*}{\makecell[l]{\textbf{Reference frame}\\\textbf{selection strategy}}}
& \multicolumn{3}{c|}{\textrm{Waymo (Lateral Shift 2m.)}}
& \multicolumn{3}{c}{\textrm{nuScenes (Side View Synthesis)}} \\
\cmidrule(lr){2-4}\cmidrule(lr){5-7}
& \textbf{FID} $\downarrow$
& \textbf{FVD} $\downarrow$
& \textbf{Motion} $\uparrow$
& \textbf{PSNR} $\uparrow$
& \textbf{SSIM} $\uparrow$
& \textbf{LPIPS} $\downarrow$ \\
\midrule
Curr + Prev 4 + Next 3
& 9.99 & 169.46 & 97.98 & 15.94 & 0.53 & 0.51 \\
Curr + Prev 7
& 10.00 & 170.64 & 97.85 & 16.20 & 0.56 & 0.49 \\
Curr + Next 7
& \textbf{9.87} & 168.95 & 98.16 & 15.54 & 0.52 & 0.54 \\
3D Scene Aware
& 9.94 & \textbf{150.52} & \textbf{98.30}
& \textbf{17.79} & \textbf{0.61} & \textbf{0.42} \\
\bottomrule
\end{tabular}%
}
\vspace{-2mm}
\caption{{\bf Effect of ablating the reference frame selection} strategy on metrics for two different NVS settings.}
\label{tab:ablation:sampling_strategies}
\end{minipage}
\vspace{-2mm}
\end{table*}

\subsection{Comparison to prior works}
\myheading{Baselines.} 
We now report several comparisons with two closely related baselines -- \textsc{Difix3D}~\citep{wu2025difix} and \textsc{Harmonizer}~\citep{zhang2026harmonizer}. \textsc{Difix3D} uses a single-step diffusion with a single reference image, while \textsc{Harmonizer} sequentially generates frames conditioned on past frames but lacks reference-frame conditioning. 
We retrained both baselines on identical data as our method, after replacing their T2I Diffusion backbones with Cosmos-Predict2 T2I-DiT-2B~\cite{nvidia2025cosmospredict2} to ensure a fair comparison. We also compare to the pretrained checkpoints for~\textsc{NeoVerse}~\citep{yang2026neoverse}.

\myheading{Lateral Shift Results.} Table~\ref{tab:virtual_translation} reports NVS results on 0, 1, and 2 m. camera shift. For FID, KID, and FVD, we pool the features from all left-, right-, and upward-shifted sequences before computing each metric. Motion Smoothness is averaged over all videos in the same combined pool. The 0 m. case 
has identical source and target cameras, and measures performance in the absence of parallax and disocclusions. The other two cases are progressively more difficult for modeling parallax and disocclusions. Here, our method consistently achieves the lowest FVD and highest VBench Motion scores. At 2 m., our FVD 
is 27.3\% lower than~\textsc{Difix3D} and 27.4\% lower than~\textsc{Harmonizer} on nuScenes. On Waymo, the gains are 23.4\% and 37.2\%, respectively. 
Under large camera shifts, our FID and KID are not always better, showing that video optimization compromises image quality.
However, FVD and motion metrics measure spatiotemporal coherence and are more relevant for high-quality video generation.
See comparisons in~\cref{fig:fig-compare} and detailed analysis in Appendix~\ref{sec:app:sec:quanti}.

Table~\ref{tab:neoverse_comparison} compares DrivENVS and the video-diffusion baseline \textsc{NeoVerse}~\citep{yang2026neoverse} on the same 81-frame sequences under a 2 m. camera shift on \textsc{nuScenes}. Our method reduces FID by 65.7\% and FVD by 33.8\%. It also reduces peak inference memory from 88 GB to 20 GB while generating at 3$\times$ higher resolution ($1024{\times}576$ vs $560{\times}336$). Our model was trained using 4 GPUs for 4 days, compared to 32 GPUs for 5 days for \textsc{NeoVerse}. As \textsc{NeoVerse} can generate at most 81 output frames, we also generated 81 frames using DrivENVS, but our method can easily generate much longer sequences with inference memory footprint independent of sequence length. See Appendix~\ref{sec:app:sec:quanti} for more details.

\myheading{Stereo Shift.}
Table~\ref{tab:argoverse2_reconstruction} reports NVS performance on Argoverse~2 stereo sequences, which enables rigorous evaluation using ground truth. Translating between the stereo cameras introduces horizontal parallax and disocclusions, requiring the model to preserve geometric alignment while completing regions visible only in the target view. 
Our method outperforms \textsc{DiFix3D} and \textsc{Harmonizer} on all metrics in this setting as well. PSNR improves over \textsc{Difix3D} by 1.88--1.93~dB and LPIPS improves by 9.8\%--10.6\%, while the higher gains are observed over~\textsc{Harmonizer}. Evaluating left-to-right and right-to-left also confirms that our model is not biased for a specific direction. 

\myheading{Side-View Synthesis.}
We generate side camera videos from the front on~\textsc{nuScenes} simulating a $55^\circ$ camera rotation. 
Table~\ref{tab:nuscenes_reconstruction} reports reconstructive metrics for both left and right side videos. Here, \textsc{Difix3D} has the best PSNR, although our method only trails by 0.66--0.70~dB. PSNR tends to favor baselines due to blur, whereas sharper frames get lower PSNR scores from small misalignment caused by depth and point cloud warping errors. However, our method excels on SSIM and LPIPS; achieving absolute SSIM gains of 0.051--0.061 and improving LPIPS by 19.2\%--22.7\%. 
\textsc{Difix3D} uses a single reference and \textsc{Harmonizer} lacks reference-conditioning and struggles to accurately render objects not simultaneously visible in the source view, often generating plausible content but inconsistent with the source video. In contrast, our model gives better appearance transfer and generates more faithful novel views than the baselines.

{
\myheading{Comparison with VDM baselines.}. We compare DrivENVS with \textsc{NeoVerse}~\citep{yang2026neoverse},
\textsc{StreetCrafter}~\citep{yan2024streetcrafter}, and the publicly released
\textsc{ReCamMaster} Wan2.1-T2V-1.3B variant~\citep{bai2025recammaster}.
The comparison uses the same held-out Waymo scenes, 81-frame sequences
at $560\times336$ resolution, and target trajectories shifted by
2\,m to the left, right, and up. FID and FVD use the same
real-reference pool and evaluation preprocessing.
Table~\ref{tab:vdm_baselines} reports quality, throughput,
and peak GPU inference memory.

Compared with the completed \textsc{NeoVerse} and \textsc{StreetCrafter} results,
DrivENVS achieves lower FID and FVD, with a reported peak memory
of 8.1\,GB versus 16.8--88.2\,GB for the video-based systems.
This comes at lower reported throughput (3.66 FPS), indicating
a quality--memory--speed trade-off.
The methods differ in training data and conditioning, so this
comparison characterizes system-level trade-offs rather than
isolating the image-versus-video backbone.
}

\subsection{Ablation Studies / Additional Analysis}

Our first ablation study (\cref{tab:ablation_study}) evaluates model components in the Lateral Shift (2 m.) setting on \textsc{Waymo}.
Rows~(2) and~(4) show the impact of multi-reference conditioning and that additional references improve upon top-$1$ conditioning. 
Conversely, rows~(3) and~(7) show that using cross-attention alone without top-$1$ conditioning is ineffective. Although able to retrieve complementary local details, cross-attention uses reference tokens as key and value projections, limiting their interaction with the generated image. Top-$1$ conditioning instead jointly updates the target and reference in the DiT, providing iterative, bidirectional interactions that improve performance. Our design combines top-$1$ joint attention with the efficient multi-reference retrieval to avoid the cost of joint attention over all reference tokens.
Rows~(4)--(7) show that relative camera-time branches help. Camera conditioning disambiguates cross-view correspondence under viewpoint changes, while time conditioning distinguishes observations of dynamic objects captured at different moments, and their combination performs best. Finally, rows~(1) and~(7) show the benefit of temporal fine-tuning for video. Row~(7) has the best overall results and confirms the impact of our architectural designs.

{We evaluate sensitivity to the motion-classification threshold
$\tau_{\mathrm{mot}}$, which measures the mean deviation of each
track's BEV centroids from their geometric-median center.
Tracks below the threshold are aggregated as stationary, while
the remaining tracks retain time-specific geometry.
Table~\ref{tab:motion_threshold} reports results on Waymo
with 2\,m camera shifts.}
\cref{tab:ablation:num_reference_images} analyzes the benefits and cost of using 1, 4, 8, and 16 reference frames. Four frames has the best FID, while eight frames has the best FVD and Motion metrics and the FID is competitive. Thus, we use 8 reference frames in our final model.
\cref{tab:ablation:sampling_strategies} compares our 3D-aware selection strategy with other alternatives.
Temporal proximity alone cannot guarantee target-view relevance: nearby frames may be redundant, occluded, or observe different surfaces under substantial camera translation or rotation. {\it Our 3D-aware strategy selects informative frames and delivers improved FVD, Motion, PSNR, SSIM, and LPIPS over the alternatives in both experiments.}
\vspace{-4mm}

\section{Conclusions}
\vspace{-2mm}
\label{sec:conclusions}
We have proposed an efficient few-step image diffusion-based architecture to enhance
artifact-prone NVS rendered frames, and autoregressively generate temporally coherent videos from novel camera trajectories. This novel architecture is used within an efficient and scalable novel-view synthesis framework well suited for simulating novel videos from monocular egocentric driving videos.
In our quantitative and qualitative evaluations, we demonstrate that the proposed neural enhancer consistently outperforms closely related generative baselines in terms of perceptual quality and temporal coherence in generated videos and also runs on a single GPU in a highly memory-efficient manner.

\subsection*{AI use statement}

Generative AI tools were used solely to refine author-written text for grammar, clarity, concision, and organization. They were not used to generate research ideas, design the method, implement code, conduct experiments, analyze data, produce results, create figures, or formulate scientific claims. All AI-assisted edits were reviewed and verified by the authors, who take full responsibility for the final content of this paper.

\subsection*{Ethics statement}

This work uses publicly released autonomous-driving datasets in accordance with their respective licenses and does not collect new personal data or involve human-subject experiments. Because \textsc{DrivENVS} generates photorealistic content, its outputs may contain hallucinated or inaccurate scene details and should not be used as factual evidence or as direct input to safety-critical driving decisions without independent verification. Performance may also reflect geographic, environmental, and demographic biases present in the training datasets. We present this method for research, simulation, and data-generation purposes and encourage responsible use with explicit disclosure of synthesized content.

\subsection*{Reproducibility statement}

The main paper specifies the proposed architecture, conditioning mechanisms, training objectives, datasets, evaluation protocols, and baselines. The appendix provides additional details on the motion-aware 4D reconstruction pipeline, double-reprojection data curation, model optimization, temporal training curriculum, inference procedure, evaluation metrics, hyperparameters, and ablation settings. We also report training resources, inference memory, runtime, and dataset-specific preprocessing to support faithful comparison and reproduction of our results. Our source code, evaluation scripts, and trained checkpoints are released.

\clearpage 

\bibliography{main}
\bibliographystyle{iclr2027_conference}
\appendix
\newpage
\section{Appendix}

\subsection{Training Procedure}
\label{app:sec:training_procedure}

We initialize the enhancer from the pretrained 2B parameters Cosmos-Predict2 T2I backbone~\citep{nvidia2025cosmospredict2}, fine-tune the entire DiT together with the newly introduced conditioning modules, and keep the VAE frozen. We use AdamW, weight decay $0.01$, a constant learning-rate schedule, and gradient clipping at $1.0$. We train on 4$\times$GB300 GPUs for approximately four days using bfloat16 precision, a per-GPU batch size of one, and no gradient accumulation, giving an effective batch size of four. We fix the random seed to $42$. Training image resolution is $1024\times576$. We follow the two-stage training schedule similar to~\textsc{Harmonizer}~\citep{zhang2026harmonizer}.
Our additional experiments show that reducing training image resolution could fit the training on 80GB A100s and using 4 reference frames could fit the training on 40GB L40s.

\myheading{Stage 1.}
We train the neural enhancer on individual coarse renderings using only $\mathcal{L}_{\mathrm{RF}}$, allowing it to learn reconstruction-guided restoration and reference conditioning before introducing temporal context.
The model is trained for $200{,}000$ optimizer steps with a learning rate of $2\times10^{-5}$. 

\myheading{Stage 2.}
Stage~2 is initialized from the Stage~1 checkpoint and fine-tuned for $100{,}000$ steps at $5\times10^{-6}$.
We randomly draw temporal samples with probability $\alpha_{\mathrm{temp}}=0.75$ mixed with single-frame samples.
Each temporal sample contains the a coarse rendered view and $K=4$ preceding source video frames.
The preceding frames serve as teacher-forced context. Only the current rendering is corrupted, and $\mathcal{L}_{\mathrm{RF}}$ supervises only its prediction. Using some single-frame samples during stage 2 preserves our model's ability to enhance single frames when the preceding frames are unavailable.

For temporal samples, we decode the predicted latent
to obtain $\widehat{\mathbf{I}}_{i}$. A frozen RAFT model~\citep{teed2020raft} estimates optical flow $\mathbf{F}_{i-k\rightarrow i}$ between each preceding clean frame and the current clean frame. We warp the predicted current frame into each preceding frame's coordinates and apply a Charbonnier consistency loss~\citep{charbonnier1994two}:
\begin{equation}
    \mathcal{L}_{\mathrm{temp}}
    =
    \frac{1}{K}
    \sum_{k=1}^{K}
    \rho\!\left(
        \mathbf{M}_{i,k}\odot
        \left[
            \mathcal{W}\!\left(
                \widehat{\mathbf{I}}_{i},
                \mathbf{F}_{i-k\rightarrow i}
            \right)
            -
            \mathbf{I}_{i-k}^{s}
        \right]
    \right),
\end{equation}
where $\mathcal{W}$ denotes backward warping and $\mathbf{M}_{i,k}$ excludes out-of-bounds samples. Stage~2 minimizes
\begin{equation}
    \mathcal{L}_{\mathrm{stage2}}
    =
    \mathcal{L}_{\mathrm{RF}}
    +
    \mathbb{1}_{\mathrm{temp}}
    \lambda_{\mathrm{temp}}
    \mathcal{L}_{\mathrm{temp}},
\end{equation}
where $\mathbb{1}_{\mathrm{temp}}$ activates temporal supervision only for temporal samples. We increase $\lambda_{\mathrm{temp}}$ linearly to $0.5$ over the first $2{,}000$ Stage-2 updates.

There is no optical flow computation during inference. The history consists of four recentmost output frames. The enhancer 
generates the first three frames without using any history, then generates subsequent frames autoregressively with the fixed-sized temporal context of four preceding frames.

\myheading{Temporal Hyperparameters.}
~\cref{tab:ablation:temporal_split} and~\cref{tab:ablation:temporal_weight} study the effect of temporal-sample probability $\alpha_{\mathrm{temp}}$ and temporal-loss weight $\lambda_{\mathrm{temp}}$ on \textsc{Waymo} on performance. Using temporal samples exclusively reduces FVD from $150.52$ to $147.20$, but increases FID from $9.94$ to $10.59$. Increasing $\lambda_{\mathrm{temp}}$ from $0.5$ to $1.0$ yields a similar trade-off: FVD improves from $150.52$ to $147.12$, whereas FID worsens from $9.94$ to $10.95$. We therefore set $\alpha_{\mathrm{temp}}=0.75$ and $\lambda_{\mathrm{temp}}=0.5$ to train our model.

\subsection{Evaluation Metrics}
\label{app:sec:evaluation_metrics}

In this section, we describe the performance metrics and our evaluation protocol.
We evaluate DrivENVS using two sets of metrics depending on whether real video frames are available for the target novel camera view. When ground truth real frames are unavailable, we measure the realism and temporal consistency of generated videos. However, when such frames are available, we measure frame-wise discrepancy between ground-truth and generated frames.

\begin{table*}[t]
\centering

\begin{minipage}[t]{0.49\textwidth}
\vspace{0pt}
\centering
\scriptsize
\setlength{\tabcolsep}{4pt}
\renewcommand{\arraystretch}{1.15}
\begin{tabular}{@{}lcccc@{}}
\toprule
$\alpha_{\mathrm{temp}}$
& \textbf{FID}$\downarrow$
& \textbf{KID}$\downarrow$
& \textbf{FVD}$\downarrow$
& \textbf{Motion}$\uparrow$ \\
\midrule
25\%  & 9.925  & 0.0075 & 160.753 & 98.214 \\
50\%  & 9.949  & 0.0072 & 155.489 & 98.285 \\
75\%  & 9.937  & 0.0071 & 150.522 & 98.303 \\
100\% & 10.587 & 0.0086 & 147.198 & 98.391 \\
\bottomrule
\end{tabular}
\captionof{table}{{\bf Effect of the temporal-sample fraction} on \textsc{Waymo} \textsc{Lateral Shift (2~m.)}.}
\label{tab:ablation:temporal_split}
\end{minipage}
\vspace{-6pt}
\hfill
\begin{minipage}[t]{0.49\textwidth}
\vspace{0pt}
\centering
\scriptsize
\setlength{\tabcolsep}{4pt}
\renewcommand{\arraystretch}{1.15}
\begin{tabular}{@{}lcccc@{}}
\toprule
$\lambda_{\mathrm{temp}}$
& \textbf{FID}$\downarrow$
& \textbf{KID}$\downarrow$
& \textbf{FVD}$\downarrow$
& \textbf{Motion}$\uparrow$ \\
\midrule
0.05 & 9.005  & 0.0032 & 188.485 & 97.755 \\
0.10 & 9.042  & 0.0032 & 179.451 & 98.002 \\
0.50 & 9.937  & 0.0071 & 150.522 & 98.303 \\
1.00 & 10.953 & 0.0091 & 147.123 & 98.411 \\
\bottomrule
\end{tabular}
\captionof{table}{{\bf Effect of the temporal-loss weight} on \textsc{Waymo} \textsc{Lateral Shift (2~m.)}.}
\label{tab:ablation:temporal_weight}
\end{minipage}
\vspace{-6pt}
\end{table*}

\subsubsection{Evaluation without Ground-Truth}
For synthetically shifted camera trajectories, no image was captured at the target viewpoint. We therefore evaluate the distribution of generated frames and videos against real source-camera videos from the same test dataset. These metrics measure visual quality and temporal realism at the dataset level; they do not measure pixelwise agreement with an unavailable target view. We compute distributional scores from features pooled across the evaluated sequences, rather than averaging independently computed per-scene scores. When reported, left, right, and upward trajectories are also evaluated as separate pools.

\noindent\textbf{Fr\'echet Inception Distance (FID).}
We use Clean-FID~\cite{parmar2022cleanfid} to extract Inception features~\cite{heusel2017fid} from individual generated and real frames. FID compares the means and covariance matrices of their feature distributions through the Fr\'echet distance. It therefore measures whether the generated frames collectively resemble real driving images in appearance and content. We pool frame features before computing the reported score; lower FID is better.

\noindent\textbf{Kernel Inception Distance (KID).}
We compute KID from 2048-dimensional Inception features extracted with TorchMetrics. For each of 100 independently sampled subsets, we draw 20 real and 20 generated frames and compute an unbiased maximum mean discrepancy using a third-degree polynomial kernel. We report the mean subset score, with sampling fixed by a random seed of 42. KID evaluates agreement between frame-feature distributions, with lower values indicating better agreement. Its TorchMetrics feature pipeline is separate from the Clean-FID pipeline used for FID.

\noindent\textbf{Fr\'echet Video Distance (FVD).}
We use the VideoGPT~\cite{yan2021videogpt} FVD implementation. Each frame is resized while preserving its aspect ratio, center-cropped to $224\times224$, and normalized before processing. The network produces a 400-dimensional video-level logit vector for each sequence. Unless otherwise specified, we treat each complete generated sequence and its corresponding real source sequence as one clip, then compute the Fr\'echet distance between the pooled generated and real video-feature distributions. Unlike the framewise FID and KID scores, FVD evaluates appearance and temporal structure jointly; lower is better.

\noindent\textbf{Motion Smoothness.}
We evaluate generated videos using the Motion Smoothness metric of VBench~\cite{huang2025vbench}. Its pretrained interpolation model predicts intermediate frames from neighboring generated frames and compares those predictions with the frames actually generated. The resulting interpolation error is converted into a per-video smoothness score; we average these scores across videos and report them on a $0$--$100$ scale. Higher scores indicate more consistent frame-to-frame motion. This metric does not require a ground-truth target-view video and should be interpreted as a measure of temporal smoothness, rather than motion or geometric accuracy.

\subsubsection{Ground Truth-based Evaluation}
For stereo and side-view synthesis, we compare each generated frame with the corresponding image captured by the target camera. If the two images have different resolutions, we resize the generated image to the target resolution using bilinear interpolation. We compute the following scores for each frame pair and report the mean over all evaluated pairs.

\noindent\textbf{Peak Signal-to-Noise Ratio (PSNR).}
We compute PSNR from the mean squared RGB error between the generated and target images, with pixel intensities normalized to $[0,1]$. The score is measured in decibels: higher PSNR indicates smaller pixelwise error.

\noindent\textbf{Structural Similarity (SSIM).}
We compute SSIM independently on the three RGB channels and average their scores. Local image statistics are estimated with an $11\times11$ Gaussian window of standard deviation $1.5$, using the standard SSIM stability constants $(0.01)^2$ and $(0.03)^2$ for images in $[0,1]$. SSIM measures local agreement in luminance, contrast, and structure; higher values are better. 

\noindent\textbf{Learned Perceptual Image Patch Similarity (LPIPS).}
We compute LPIPS with the pretrained feature network, comparing the generated and target images through their learned feature responses. TorchMetrics normalizes the $[0,1]$ RGB inputs for this network. LPIPS captures perceptual differences that may not be reflected by pixelwise error; lower values indicate closer perceptual agreement.

\subsection{Implementation Details: 4D Reconstruction pipeline}
\label{sec:app:sec:4drecon}
Our 4D reconstruction pipeline produces coarse views for the neural enhancer. From a calibrated monocular video, it aggregates stationary points into a fused static point cloud and retains moving object points as time-specific dynamic point clouds. For each target camera pose and timestamp, the static and time-specific dynamic geometry is rendered into a coarse novel view and coverage mask.

\myheading{Input and 4D Representation.} Given a calibrated monocular video $\mathcal{V} = \{(\mathbf{I}_i,\mathbf{K}_i,\mathbf{T}_i)\}_{i=1}^{N}$,  where \(\mathbf{I}_i\), \(\mathbf{K}_i\), and \(\mathbf{T}_i\) denote the RGB image, camera-intrinsic matrix, and extrinsic pose at timestep \(i\), respectively, we reconstruct a static point cloud \(\mathcal{P}^{s}\) and a dynamic point cloud \(\mathcal{P}_{i}^{d}\) for each timestep. The resulting motion-aware 4D representation is denoted as: \begin{equation} \mathcal{P} = \bigl( \mathcal{P}^{s}, \{\mathcal{P}_{i}^{d}\}_{i=1}^{N} \bigr). \end{equation} The static component aggregates stationary observations across the sequence, whereas the dynamic component preserves moving objects only at their corresponding timesteps, avoiding duplicated geometry along object trajectories. 

\myheading{Metric Multiview Reconstruction.} We use DA3~\citep{lin2025depthanything} to estimate dense depth maps \(\widehat{\mathbf{D}}_i\), confidence maps, and camera poses from the input video. After converting both the predicted and calibrated poses to camera-to-world form, we have $\widehat{\mathbf{T}}_i = [\widehat{\mathbf{R}}_i \mid \widehat{\mathbf{t}}_i], \mathbf{T}_i = [\mathbf{R}_i \mid \mathbf{t}_i].$ Because these transformations map camera coordinates into the world coordinate system, \(\widehat{\mathbf{t}}_i\) and \(\mathbf{t}_i\) are the predicted and calibrated camera translations, respectively. We then estimate Umeyama transformation jointly over the complete camera trajectory: \begin{equation} \begin{aligned} (s^{\star},\mathbf{Q}^{\star},\mathbf{b}^{\star}) = \underset{ s>0,\, \mathbf{Q}\in\mathrm{SO}(3),\, \mathbf{b}\in\mathbb{R}^{3} }{\operatorname{argmin}} \sum_{i=1}^{N} \left\| \mathbf{t}_i - \left( s\mathbf{Q}\widehat{\mathbf{t}}_i + \mathbf{b} \right) \right\|_{2}^{2}. \end{aligned} \end{equation} The recovered scale converts every predicted depth map into metric units, \(\mathbf{D}_i=s^{\star}\widehat{\mathbf{D}}_i\). We retain the calibrated poses \(\mathbf{T}_i\), placing all reconstructed frames in the \textit{same metric world coordinate} system. Let \(\Omega_i\) denote 80\% pixels retained after confidence filtering. For each \(\mathbf{u}=(u_x,u_y)\in\Omega_i\), we define its homogeneous image coordinate, back-project it into the world coordinate system and assign each point its corresponding RGB value produces the metric colored point cloud as: 
\begin{equation}
\begin{aligned}
\bar{\mathbf{u}} &= [u_x, u_y, 1]^\top, \\
\mathbf{p}_i(\mathbf{u})
&= \mathbf{R}_i
\left(
\mathbf{D}_i(\mathbf{u})\,\mathbf{K}_i^{-1}\bar{\mathbf{u}}
\right)
+ \mathbf{t}_i, \\
\mathcal{P}_i
&=
\left\{
\bigl(\mathbf{p}_i(\mathbf{u}),\,\mathbf{I}_i(\mathbf{u})\bigr)
\;\middle|\;
\mathbf{u}\in\Omega_i
\right\}.
\end{aligned}
\end{equation}

\myheading{Motion Segmentation and Rendering.}
We use SAM~3~\cite{carion2025sam} tracks to separate stationary and moving geometry. For each tracked instance, we compute its bird's-eye-view (BEV) centroid across the frames in which it is observed and measure its average displacement from the track's geometric-median center. Tracks with displacement below \(\tau_{\mathrm{mot}}=2.0~m.\) are treated as stationary, while the remaining tracks are kept timestep-specific. We aggregate all stationary points into a global static cloud \(\mathcal{P}^{s}\) and combine it with the dynamic cloud \(\mathcal{P}_{i}^{d}\) when rendering timestep \(i\). Source frames are ranked by the number of points that remain visible from the target camera.

Here, \textsc{SplitByMotion} assigns background and stationary-instance points to \(\mathcal{P}_{i}^{s}\), and moving-instance points to \(\mathcal{P}_{i}^{d}\). \textsc{ZBufferProject} projects a point cloud with z-buffer visibility $\tau_z=0.3$ and returns its rendered image, depth map, and binary coverage mask. \textsc{RelevanceScore} calculates the number of source points which are co-visible with the target view. This procedure is used during testing to render novel viewpoints from a monocular video. Detailed implementation is presented in Algo.~\ref{alg:motion_aware_reconstruction}.

\myheading{Double-Reprojection Training Pairs.}
To construct pixel-aligned training pairs, we perturb the source camera and project \(\mathcal{P}_i\) into the resulting virtual view (\textsc{Left 2m./Right 2m./Up 2m./Down 1m.}). Only points visible after virtual-view z-buffering are retained and reprojected back to the original camera. This produces a degraded rendering that remains pixel-aligned with the clean source image \(\mathbf{I}_i\). We then fill uncovered non-dynamic regions using the aggregated static cloud \(\mathcal{P}^{s}\).

\textsc{VisiblePoints} retains points whose projected depth agrees with the virtual-view z-buffer within a local neighborhood and tolerance \(\tau_z\). The resulting coarse image therefore preserves visibility, disocclusion, and point-rendering artifacts while remaining exactly aligned with the clean target \(\mathbf{I}_i\). Therefore, this procedure produces four training samples for each image in the dataset. See Algo.~\ref{alg:double_reprojection} for more details.

\begin{algorithm}[t]
\small
\caption{Motion-Aware 4D Reconstruction and Rendering}
\label{alg:motion_aware_reconstruction}
\begin{algorithmic}[1]
\Statex \textbf{Input:}
Calibrated video
\(\mathcal{V}=\{(\mathbf{I}_i,\mathbf{K}_i,\mathbf{T}_i)\}_{i=1}^{N}\),
per-frame point clouds \(\{\mathcal{P}_i\}_{i=1}^{N}\),
tracked masks \(\{\mathbf{M}_{i,m}\}\),
target cameras \(\{(\mathbf{K}'_i,\mathbf{T}'_i)\}_{i=1}^{N}\),
motion threshold \(\tau_{\mathrm{mot}}\), and number of references \(K\)

\For{each tracked instance \(m\)}
    \State Compute BEV centroids
    \(\{\mathbf{b}_{i,m}\}_{i\in\mathcal{T}_m}\)
    \State \(\bar{\mathbf{b}}_m
        \gets
        \operatorname{median}
        (\{\mathbf{b}_{i,m}\}_{i\in\mathcal{T}_m})\)
    \State \(\displaystyle
        \delta_m
        \gets
        \frac{1}{|\mathcal{T}_m|}
        \sum_{i\in\mathcal{T}_m}
        \|\mathbf{b}_{i,m}-\bar{\mathbf{b}}_m\|_2\)
    \State Label \(m\) as stationary if
    \(\delta_m<\tau_{\mathrm{mot}}\), otherwise dynamic
\EndFor

\For{\(i=1,\ldots,N\)}
    \State \((\mathcal{P}_{i}^{s},\mathcal{P}_{i}^{d})
        \gets
        \Call{SplitByMotion}{
            \mathcal{P}_i,\{\mathbf{M}_{i,m}\}_m}\)
\EndFor

\State \(\displaystyle
    \mathcal{P}^{s}
    \gets
    \bigcup_{i=1}^{N}\mathcal{P}_{i}^{s}\)

\For{\(i=1,\ldots,N\)}
    \State \(\displaystyle
        (\widetilde{\mathbf{I}}_i,\_,\mathbf{C}_i)
        \gets
        \Call{ZBufferProject}{
            \mathcal{P}^{s}\cup\mathcal{P}_{i}^{d},
            \mathbf{K}'_i,\mathbf{T}'_i}\)

    \For{\(j=1,\ldots,N\)}
        \State \(\displaystyle
            s_{ij}
            \gets
            \Call{RelevanceScore}{
                \mathcal{P}_j,\mathbf{K}'_i,\mathbf{T}'_i}\)
    \EndFor

    \State \(\displaystyle
        \mathcal{V}_{i}^{r}
        \gets
        \Call{TopKReferences}{
            \mathcal{V},\{s_{ij}\}_{j=1}^{N},K}\)
\EndFor

\State \Return
\(\mathcal{P}^{s}\),
\(\{\mathcal{P}_{i}^{d}\}_{i=1}^{N}\), and
\(\{\widetilde{\mathbf{I}}_i,
\mathbf{C}_i,
\mathcal{V}_{i}^{r}\}_{i=1}^{N}\)
\end{algorithmic}
\end{algorithm}

\begin{algorithm}[t]
\small
\caption{Double-Reprojection Training-Pair Construction}
\label{alg:double_reprojection}
\begin{algorithmic}[1]
\Statex \textbf{Input:}
Calibrated video
\(\mathcal{V}=\{(\mathbf{I}_j,\mathbf{K}_j,\mathbf{T}_j)\}_{j=1}^{N}\),
per-frame point clouds \(\{\mathcal{P}_j\}_{j=1}^{N}\),
static cloud \(\mathcal{P}^{s}\), target index \(i\),
dynamic mask \(\mathbf{M}_{i}^{d}\), depth tolerance \(\tau_z\),
and number of references \(K\)

\State \(\mathbf{T}_{i}^{v}
    \gets
    \Call{Perturb}{\mathbf{T}_i}\)

\State \(\displaystyle
    (\_,\mathbf{D}_{i}^{v},\_)
    \gets
    \Call{ZBufferProject}{
        \mathcal{P}_i,\mathbf{K}_i,\mathbf{T}_{i}^{v}}\)

\State \(\displaystyle
    \mathcal{P}_{i}^{\mathrm{vis}}
    \gets
    \Call{VisiblePoints}{
        \mathcal{P}_i,\mathbf{D}_{i}^{v},
        \mathbf{K}_i,\mathbf{T}_{i}^{v},\tau_z}\)

\State \(\displaystyle
    (\widetilde{\mathbf{I}}_i,\_,\mathbf{C}_i)
    \gets
    \Call{ZBufferProject}{
        \mathcal{P}_{i}^{\mathrm{vis}},
        \mathbf{K}_i,\mathbf{T}_i}\)

\State \(\displaystyle
    \Omega_{i}^{\mathrm{fill}}
    \gets
    \left\{
        \mathbf{u}\;\middle|\;
        \mathbf{C}_i(\mathbf{u})=0,\,
        \mathbf{M}_{i}^{d}(\mathbf{u})=0
    \right\}\)

\State Project \(\mathcal{P}^{s}\) into
\((\mathbf{K}_i,\mathbf{T}_i)\) and fill valid pixels in
\(\Omega_{i}^{\mathrm{fill}}\)

\State Update
\(\widetilde{\mathbf{I}}_i\) and
\(\mathbf{C}_i\)

\For{\(j=1,\ldots,N\)}
    \State \(\displaystyle
        s_{ij}
        \gets
        \Call{VisibleCount}{
            \mathcal{P}_j,\mathbf{K}_i,\mathbf{T}_i}\)
\EndFor

\State \(\displaystyle
    \mathcal{V}_{i}^{r}
    \gets
    \Call{TopKReferences}{
        \mathcal{V},\{s_{ij}\}_{j=1}^{N},K}\) (exclude target $i$)

\State \Return
\((\mathbf{C}_i,
\widetilde{\mathbf{I}}_i,
\mathbf{I}_i,
\mathcal{V}_{i}^{r})\)
\end{algorithmic}
\end{algorithm}

\begin{table*}[t]
\footnotesize
\centering
\small
\setlength{\tabcolsep}{3pt}
\begin{tabular}{@{}c l l c c c@{}}
\toprule
& & &
\multicolumn{3}{c}{\textbf{Generation Quality}} \\
\cmidrule(lr){4-6}
\textbf{Shift}
& \textbf{Method}
& \textbf{Backbone}
& \textbf{FID} $\downarrow$
& \textbf{FVD} $\downarrow$
& \textbf{Motion} $\uparrow$ \\
\midrule

\multirow{2}{*}{$0\,\mathrm{m}$.}
& NeoVerse
& Wan2.1-T2V-14B
& 14.884 & 206.130 & \textbf{98.481} \\

& \textbf{Ours}
& Cosmos-Predict2 T2I-2B
& \textbf{1.656} & \textbf{20.321} & 98.450 \\

\midrule

\multirow{2}{*}{$1\,\mathrm{m}$.}
& NeoVerse
& Wan2.1-T2V-14B
& 27.634 & 255.757 & \textbf{98.396} \\

& \textbf{Ours}
& Cosmos-Predict2 T2I-2B
& \textbf{7.095} & \textbf{112.837} & 98.201 \\

\midrule

\multirow{2}{*}{$2\,\mathrm{m}$.}
& NeoVerse
& Wan2.1-T2V-14B
& 40.409 & 312.384 & \textbf{98.315} \\

& \textbf{Ours}
& Cosmos-Predict2 T2I-2B
& \textbf{13.851} & \textbf{206.879} & 98.119 \\

\bottomrule
\end{tabular}

\caption{\textbf{Comparison with \textsc{NeoVerse} on \textsc{nuScenes}.}
We evaluate 81-frame rollouts under target-camera translations of
$0$, $1$, and $2\,\mathrm{m}$. NeoVerse generates at
$560\times336$ resolution, our method generates at
$1024\times576$.}
\label{tab:neoverse_comparison_app}
\end{table*}

\begin{table}[t]
\footnotesize
\centering
\small
\setlength{\tabcolsep}{2pt}
\renewcommand{\arraystretch}{1.12}
\begin{tabular}{@{}lccc@{}}
\toprule
&
&
\multicolumn{2}{c}{\textbf{Inference Cost}} \\
\cmidrule(lr){3-4}
\textbf{Method}
& \textbf{Training Resources}
& \textbf{FPS} $\uparrow$
& \textbf{Peak Mem. (GB)} $\downarrow$ \\
\midrule

NeoVerse
& 32 GPUs / 5 days
& \textbf{6.750}
& 88.463 \\

\textbf{Ours}
& \textbf{4 GPUs / 4 days}
& 0.717
& \textbf{19.392} \\

\bottomrule
\end{tabular}
\caption{\textbf{Training resources and inference cost.}
Inference throughput (FPS) is normalized over a complete 81-frame video by dividing the number of generated frames by the total rollout time. Peak GPU memory is measured during the same rollout. NeoVerse generates at $560\times336$ resolution, ours generates at $1024\times576$.}
\label{tab:training_inference_cost}
\vspace{-8pt}
\end{table}

\begin{table}[t]
    \centering
    \color{black}
    \arrayrulecolor{black}
    \captionsetup{
        labelfont={color=black},
        textfont={color=black}
    }
    \small
    \setlength{\tabcolsep}{5pt}
    \begin{tabular}{llrrr}
        \toprule
        Method & Resolution & Frames
        & \shortstack{Inference runtime (s)$\downarrow$}
        & \shortstack{Inference memory (GB)$\downarrow$} \\
        \midrule
        NeoVerse & $560\times336$ & 25 & 4.3 & 55.9 \\
        DrivENVS & $560\times336$ & 25 & 6.8 & 8.1 \\
        \midrule
        NeoVerse & $560\times336$ & 81 & 12.2 & 88.2 \\
        DrivENVS & $560\times336$ & 81 & 22.1 & 8.1 \\
        \midrule
        NeoVerse & $560\times336$ & 200 & N/A & N/A \\
        DrivENVS & $560\times336$ & 200 & 54.6 & 8.1 \\
        \midrule
        DrivENVS & $1024\times576$ & 200 & 279.5 & 19.3 \\
        \bottomrule
    \end{tabular}%
    
    \arrayrulecolor{black}

    \caption{\textbf{DrivENVS and NeoVerse at different sequence lengths.}
    Evaluation on Waymo with 2\,m camera shifts.
    The final row reports higher-resolution DrivENVS generation.}
    \label{tab:runtime_length_scaling}
\end{table}

\begin{table}[t]
    \centering
    \color{black}
    \arrayrulecolor{black}
    \captionsetup{
        labelfont={color=black},
        textfont={color=black}
    }
    \small
    \setlength{\tabcolsep}{6pt}

    \begin{tabular}{ll|rrr}
        \toprule
        Depth estimator DA-3 & Segmentation/tracking
        & FID$\downarrow$ & KID$\downarrow$ & FVD$\downarrow$ \\
        \midrule
        NESTED-GIANT-LARGE-1.1 (1.4B)
        & SAM3
        & \textbf{9.937} & \textbf{0.0071} & \textbf{150.522} \\
        METRIC-LARGE (0.35B)
        & SAM3
        & 11.273 & 0.0077 & 156.363 \\
        NESTED-GIANT-LARGE-1.1 (1.4B)
        & Grounding DINO + SAM2
        & 10.328 & 0.0074 & 154.687 \\
        \bottomrule
    \end{tabular}%
    \arrayrulecolor{black}

    \caption{\textbf{Sensitivity to upstream depth and
    segmentation/tracking models.}
    The first row uses the default models.
    The subsequent rows replace the depth estimator and the
    segmentation/tracking pipeline, respectively.}
    \label{tab:upstream_model_sensitivity}
\end{table}

\subsection{Detailed Quantitative Results}
\label{sec:app:sec:quanti}
\myheading{Comparison with VDM-Based \textsc{NeoVerse}.}
\Cref{tab:neoverse_comparison_app,tab:training_inference_cost} compare both methods using the same 81-frame evaluation. Across all camera shifts, \textsc{DrivENVS} substantially improves FID and FVD while maintaining comparable motion scores and generating \(3.1\times\) as many pixels as \textsc{NeoVerse}. As a VDM, \textsc{NeoVerse} generates the entire 81-frame video jointly in a single forward pass. Although this provides higher throughput (\(6.750\) FPS), its output length is fixed: all frames must reside in one spatiotemporal latent, and generating beyond 81 frames is not supported. Extending this horizon would further increase the temporal-token and attention footprint beyond its already substantial \(88.5\)-GB peak memory. In contrast, \textsc{DrivENVS} autoregressively refines one target frame at a time using fixed-size reference and history windows. It therefore requires only \(19.4\) GB of peak memory, \(4.6\times\) less than \textsc{NeoVerse}, while supporting rollouts beyond 81 frames without increasing peak memory. This flexibility comes at lower throughput (\(0.717\) FPS), as frames are generated sequentially. \textsc{DrivENVS} also uses substantially fewer training resources, reducing the training budget from \(32\) GPUs for 5 days to \(4\) GPUs for 4 days. These results demonstrate that our autoregressive design enables long and high-resolution video generation even on a single \(20\)-GB GPU.

{\color{black}
We further reports total generation
runtime and peak GPU memory for different sequence lengths in ~\cref{tab:runtime_length_scaling}. DrivENVS generates sequentially and can continue as additional
coarse target renderings become available. We refine successive target frames using fixed-size reference and history windows so
increasing the output length does not increase
the number of frames jointly processed by the enhancer. Therefore, our inference memory is the same and runtime is linearly scalable to the number of input frames.
}

{\color{black}
\myheading{Sensitivity to upstream models}.
We assess dependence on the preprocessing models by separately
replacing DA3NESTED-GIANT-LARGE-1.1 with DA3METRIC-LARGE for
depth estimation, and SAM3 with Grounding DINO + SAM2 for
segmentation and tracking.
Table~\ref{tab:upstream_model_sensitivity} reports the results.
The default combination achieves the lowest FID, KID, and FVD;
FVD increases from 150.522 to 156.363 and 154.687 under the
depth and segmentation/tracking substitutions.
}

\myheading{Detailed Lateral-Shift Results.}
{\color{black}
We extend the Waymo evaluation from 2\,m to 3\,m and 4\,m
camera shifts using the same frozen DrivENVS checkpoint,
without offset-specific fine-tuning.
Across translation magnitudes, we retain the same scenes,
source frames, shift directions, sequence lengths, and resolution.
Table~\ref{tab:larger_translation} reports the results.
FID, KID, and FVD increase with translation magnitude,
indicating quality degradation at larger viewpoint shifts.
}

~\cref{tab:nuscenes:detailed_monocular_shift_1m},
~\cref{tab:nuscenes:detailed_monocular_shift_2m},
~\cref{tab:waymo:detailed_monocular_shift_1m}, and
~\cref{tab:waymo:detailed_monocular_shift_2m} provide a fine-grained analysis of each direction in the \textsc{Lateral Shift} benchmark across \textsc{Waymo} and \textsc{nuScenes} and displacement magnitudes. Furthermore, additional video metrics from VBench~\cite{huang2025vbench} are also reported. \textsc{DrivENVS} consistently improves video-level temporal quality across left, right, and upward shifts, achieving the best FVD and Motion Smoothness in all four settings. These gains persist at ($2~\mathrm{m}$.), demonstrating that the improvement is consistent across shift directions and remains robust under larger viewpoint changes. These tables are supplementary to ~\cref{tab:virtual_translation}.

\begin{figure*}[t]
\vspace*{-0.5em}
  \centering
  \includegraphics[width=0.7\linewidth]{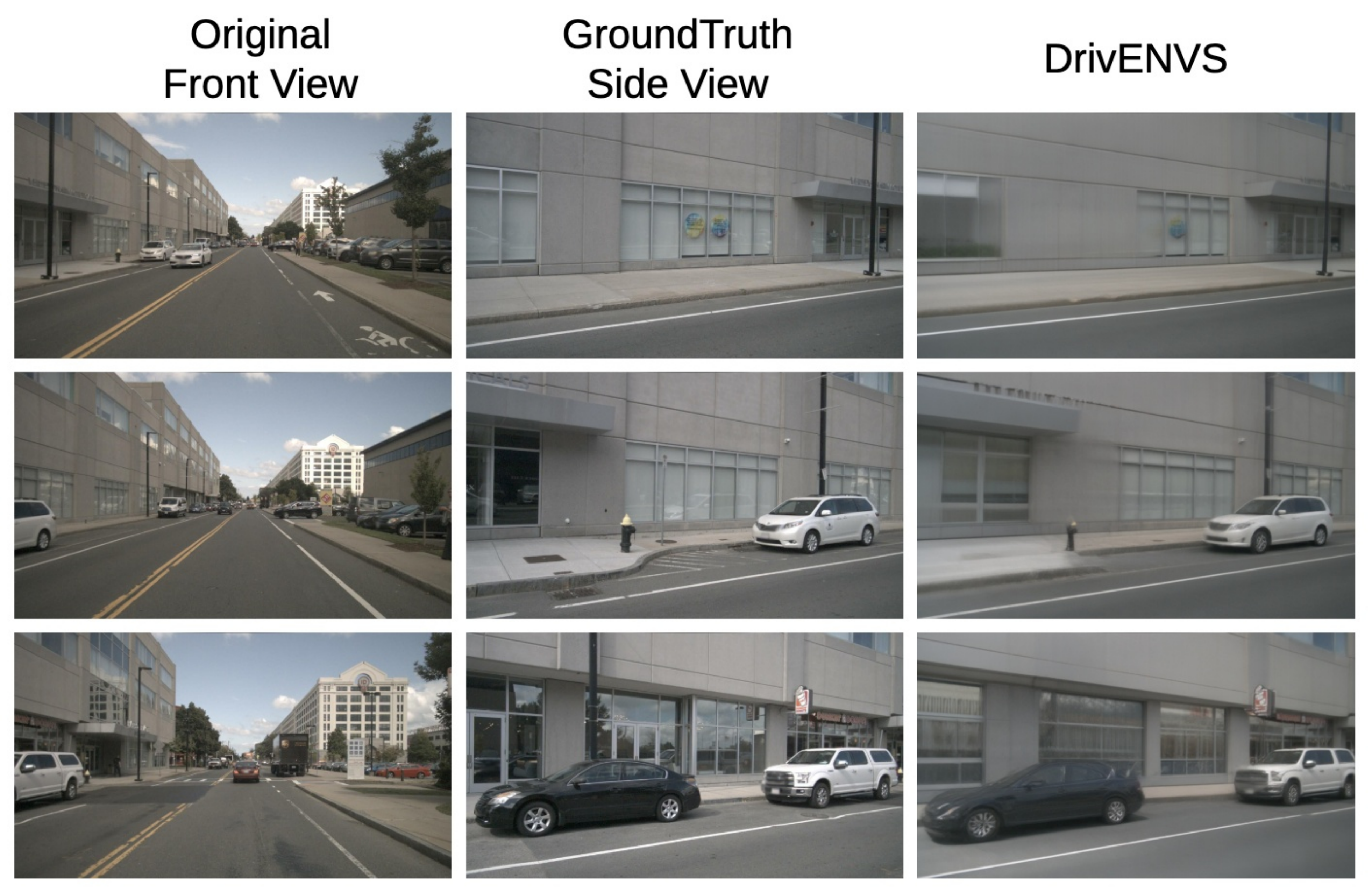}
   \caption{\textsc{\bf Side-View Synthesis:} Results for Front-to-Left camera synthesis on \textsc{nuScenes}.}
   \label{fig:fig-app-nusc_side}
\end{figure*}

~\cref{fig:fig-app-nusc_side} presents side-view synthesis results for \textsc{nuScenes}. For each target frame, \textsc{DrivENVS} retrieves geometrically overlapping references from the source front-view video to recover appearance details and content revealed by the viewpoint change. The synthesized views closely preserve the target-side scene layout, vehicles, pedestrians, and background structure despite the large camera displacement.

\begin{figure*}[t]
\vspace*{-0.5em}
  \centering
  \includegraphics[width=0.9\linewidth]{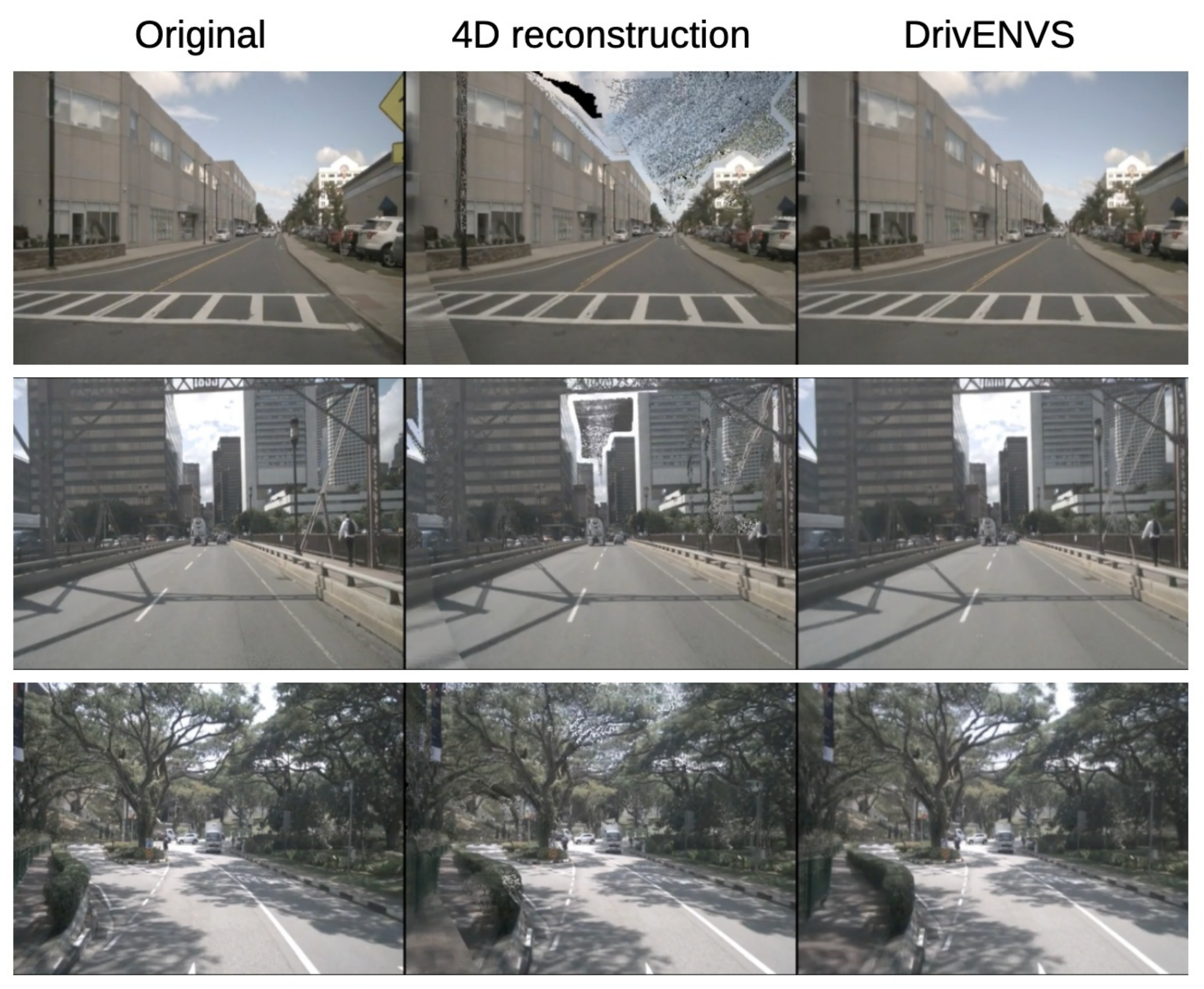}
   \caption{\textsc{\bf Lateral Shift Qualitative Results (nuScenes Left 1 m.)}}
   \label{fig:fig-app-nusc_l1m}
\end{figure*}

\begin{figure*}[t]
\vspace*{-0.5em}
  \centering
  \includegraphics[width=0.9\linewidth]{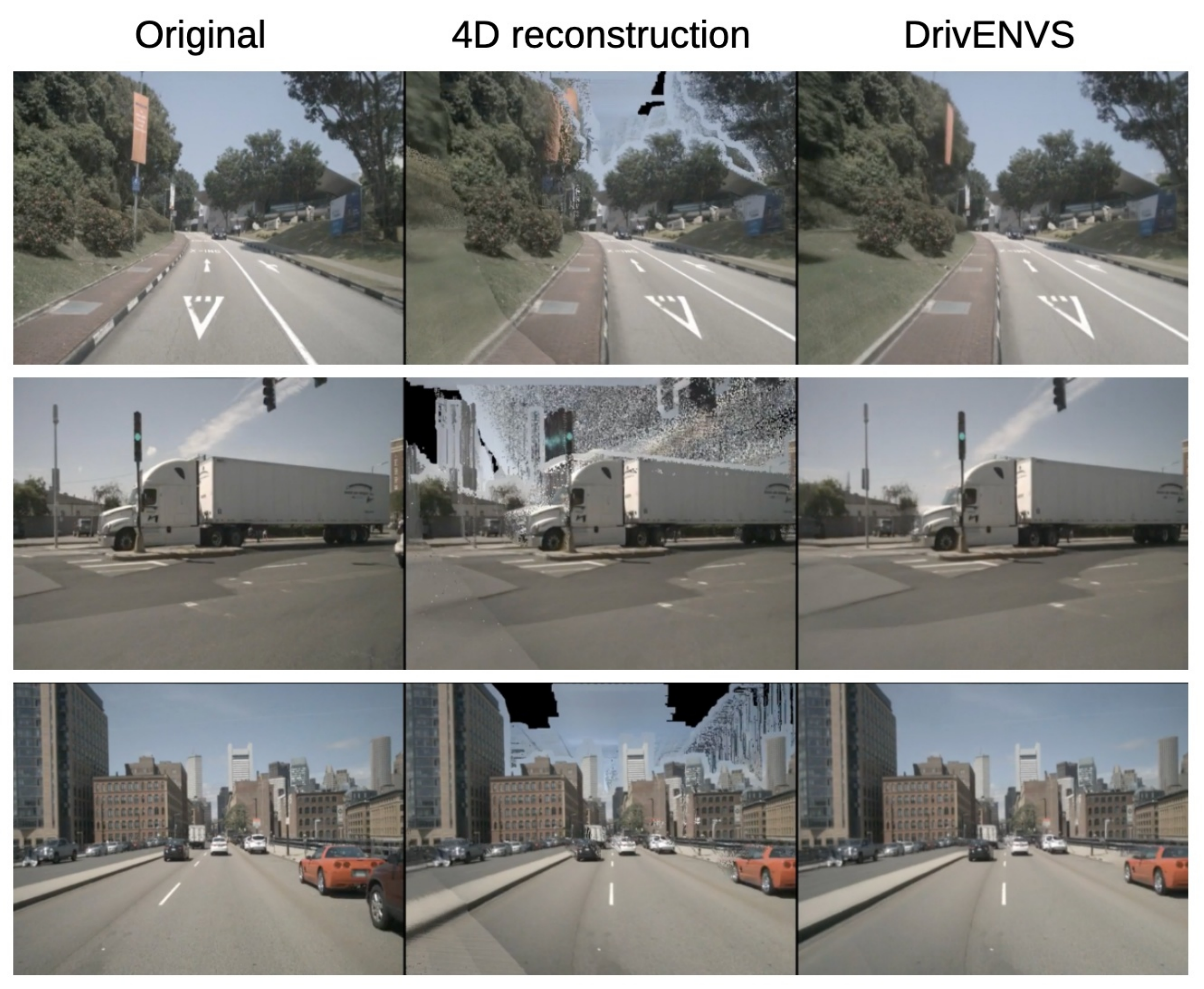}
   \caption{\textsc{\bf Lateral Shift Qualitative Results (nuScenes Left 2 m.)}}
   \label{fig:fig-app-nusc_l2m}
\end{figure*}

\begin{figure*}[t]
\vspace*{-0.5em}
  \centering
  \includegraphics[width=0.9\linewidth]{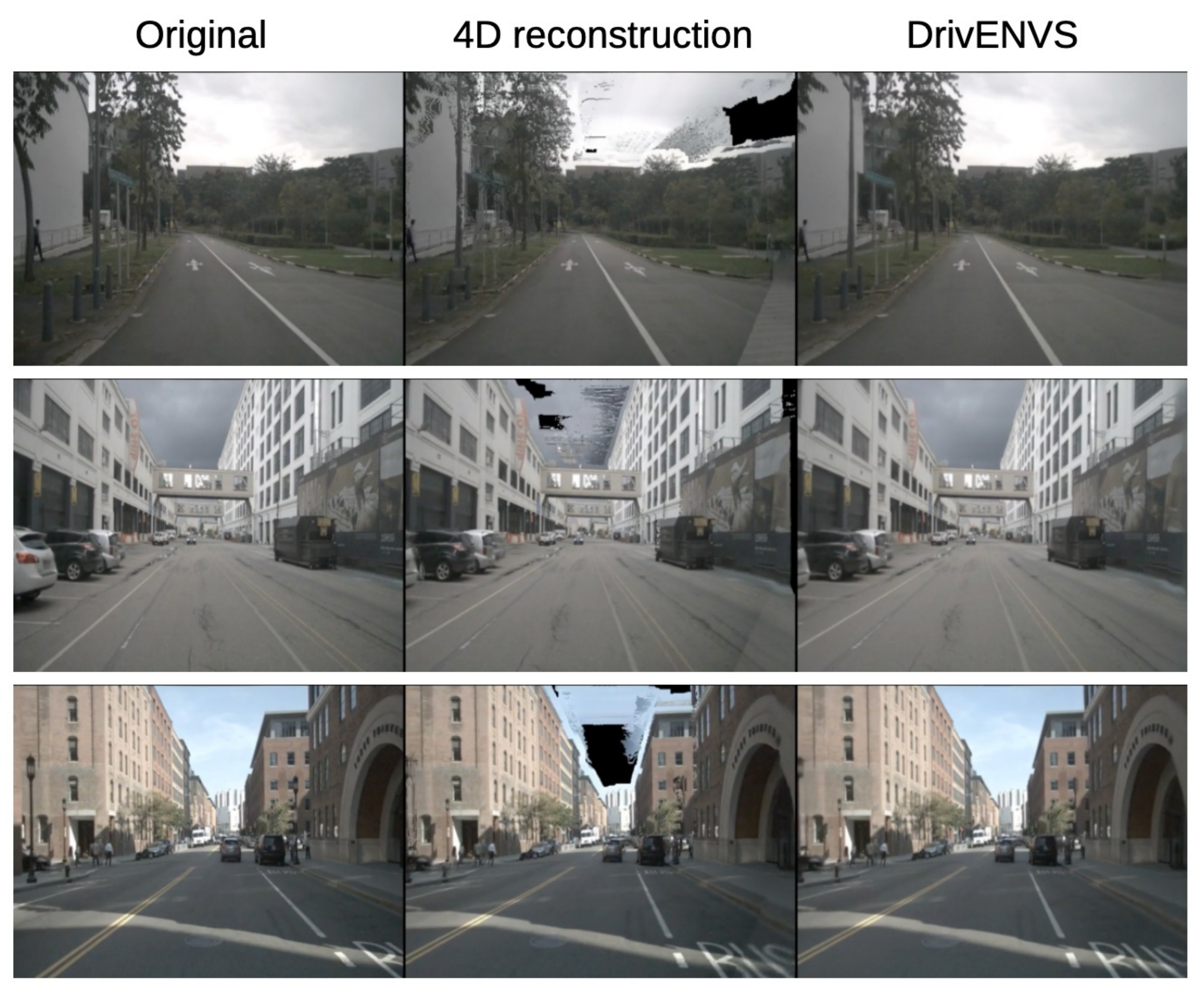}
   \caption{\textsc{\bf Lateral Shift Qualitative Results (nuScenes Right 1 m.)}}
   \label{fig:fig-app-nusc_r1m}
\end{figure*}

\begin{figure*}[t]
\vspace*{-0.5em}
  \centering
  \includegraphics[width=0.9\linewidth]{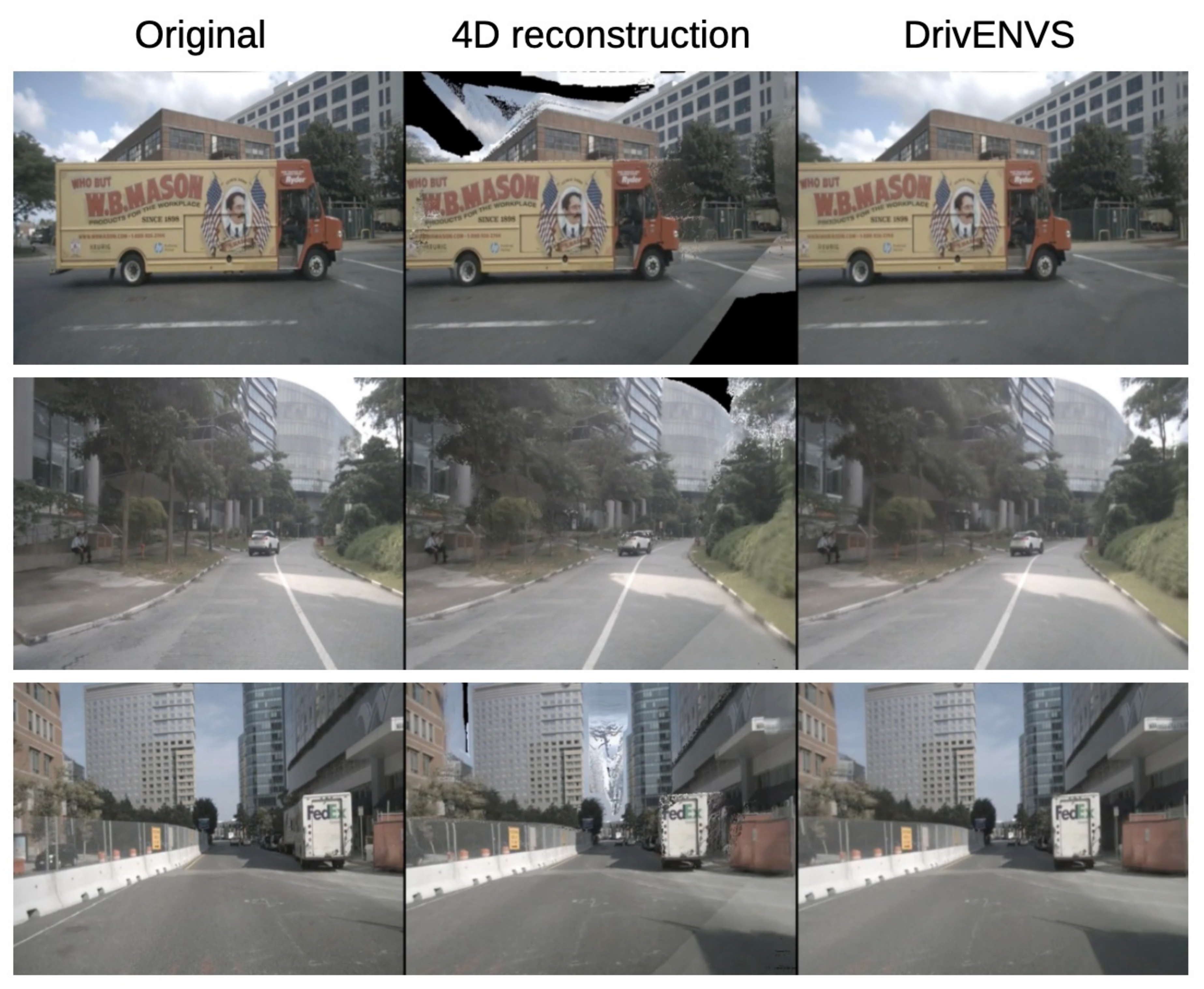}
   \caption{\textsc{\bf Lateral Shift Qualitative Results (nuScenes Right 2 m.)}}
   \label{fig:fig-app-nusc_r2m}
\end{figure*}

\begin{figure*}[t]
\vspace*{-0.5em}
  \centering
  \includegraphics[width=0.9\linewidth]{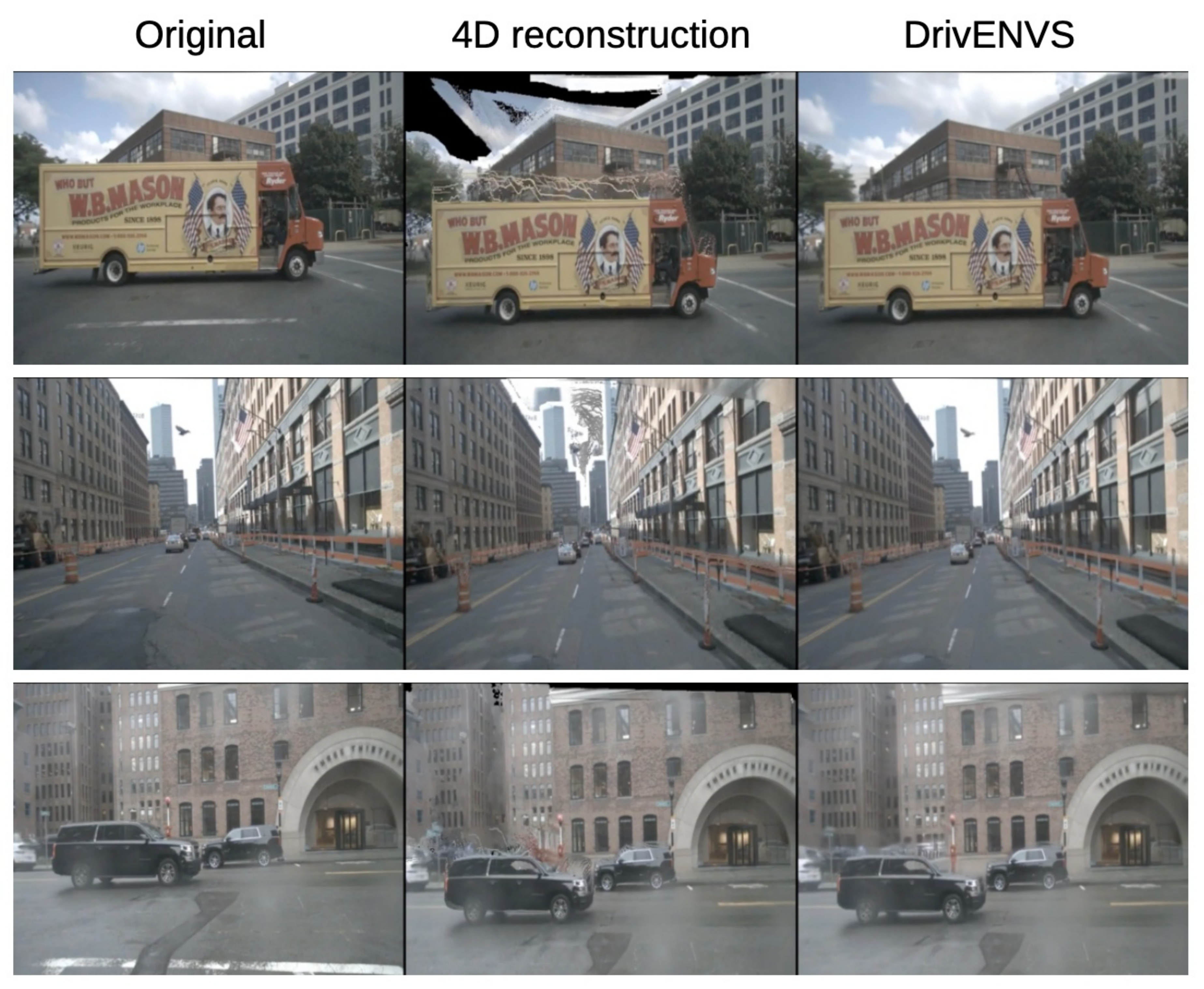}
  \caption{\textsc{\bf Lateral Shift Qualitative Results (nuScenes Up 1 m.)}}
  \label{fig:fig-app-nusc_u1m}
\end{figure*}

\begin{figure*}[t]
\vspace*{-0.5em}
  \centering
  \includegraphics[width=0.9\linewidth]{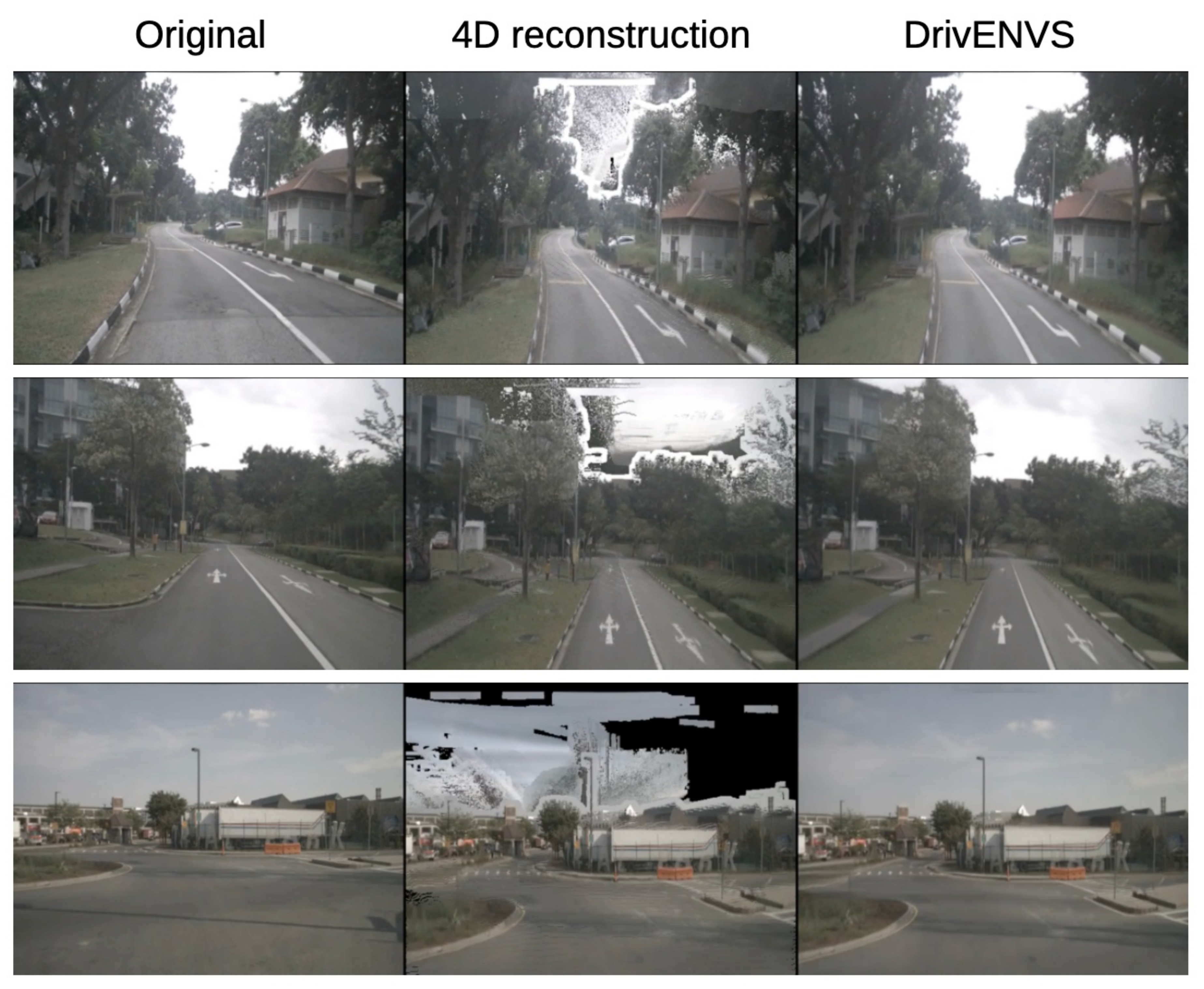}
  \caption{\textsc{\bf Lateral Shift Qualitative Results (nuScenes Up 2 m.)}}
  \label{fig:fig-app-nusc_u2m}
\end{figure*}

\begin{figure*}[t]
\vspace*{-0.5em}
  \centering
  \includegraphics[width=0.9\linewidth]{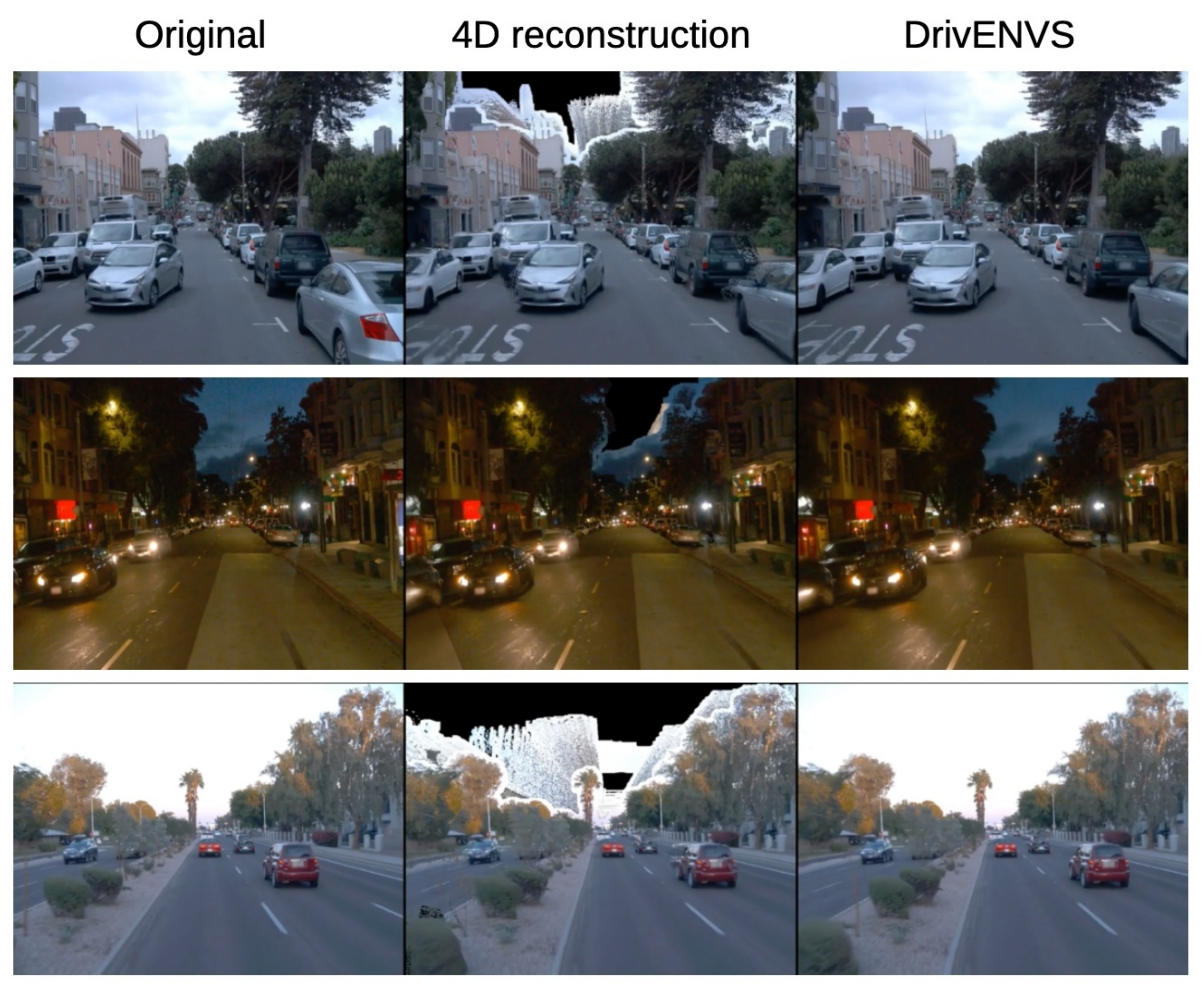}
  \caption{\textsc{\bf Lateral Shift Qualitative Results (Waymo Left 1 m.)}}
  \label{fig:fig-app-waymo_l1m}
\end{figure*}

\begin{figure*}[t]
\vspace*{-0.5em}
  \centering
  \includegraphics[width=0.9\linewidth]{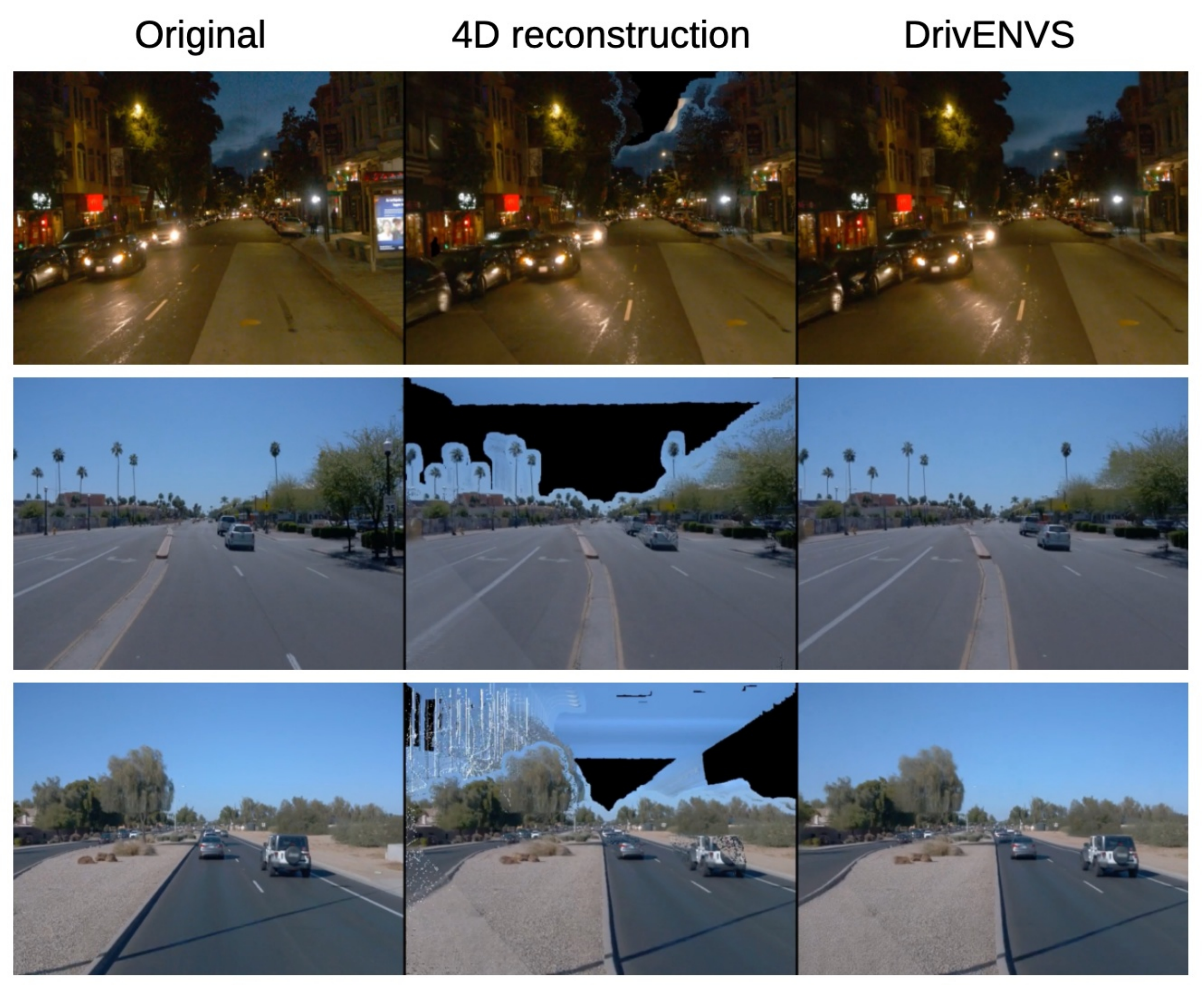}
  \caption{\textsc{\bf Lateral Shift Qualitative Results (Waymo Left 2 m.)}}
  \label{fig:fig-app-waymo_l2m}
\end{figure*}

\begin{figure*}[t]
\vspace*{-0.5em}
  \centering
  \includegraphics[width=0.9\linewidth]{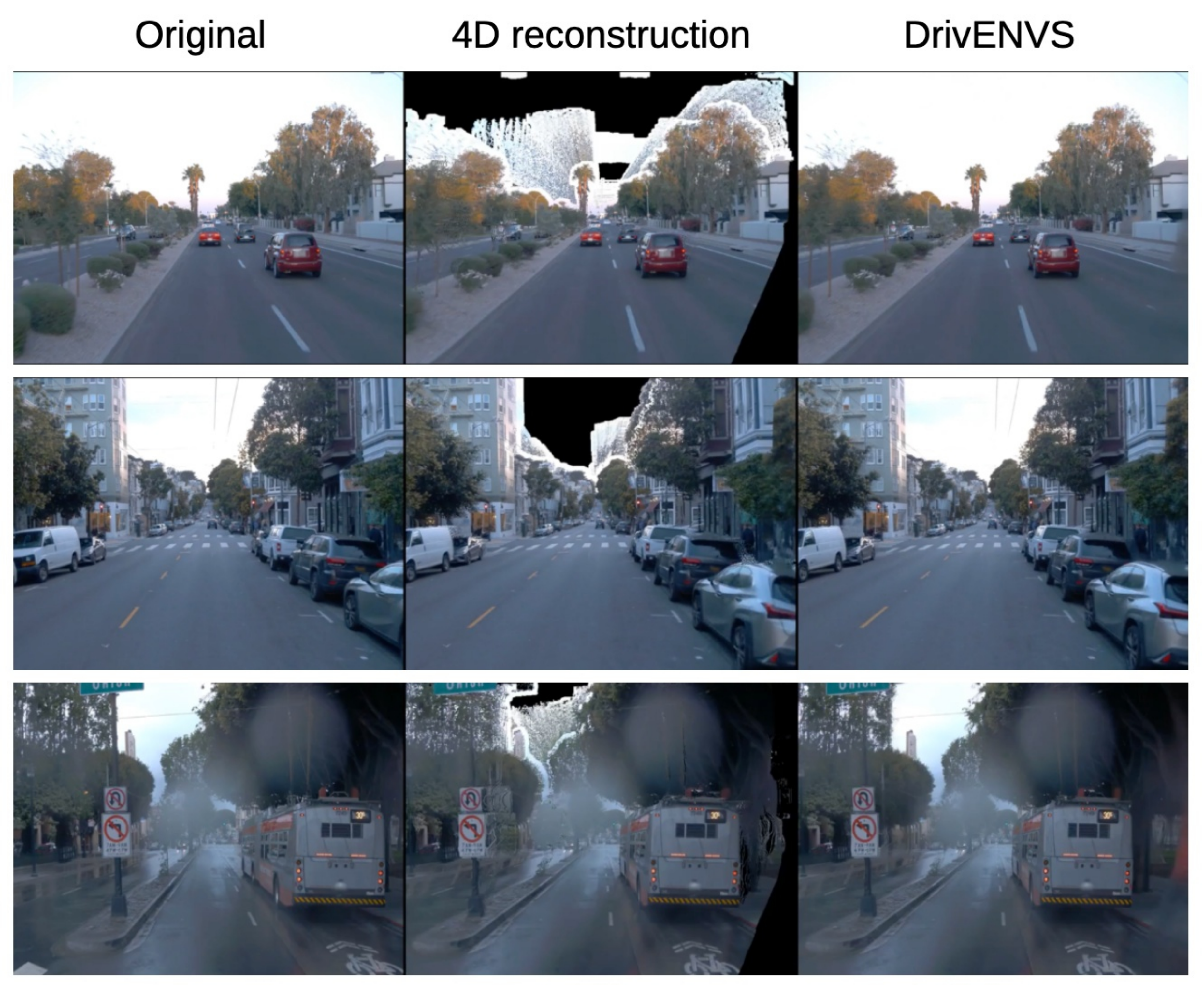}
  \caption{\textsc{\bf Lateral Shift Qualitative Results (Waymo Right 1 m.)}}
  \label{fig:fig-app-waymo_r1m}
\end{figure*}

\begin{figure*}[t]
\vspace*{-0.5em}
  \centering
  \includegraphics[width=0.9\linewidth]{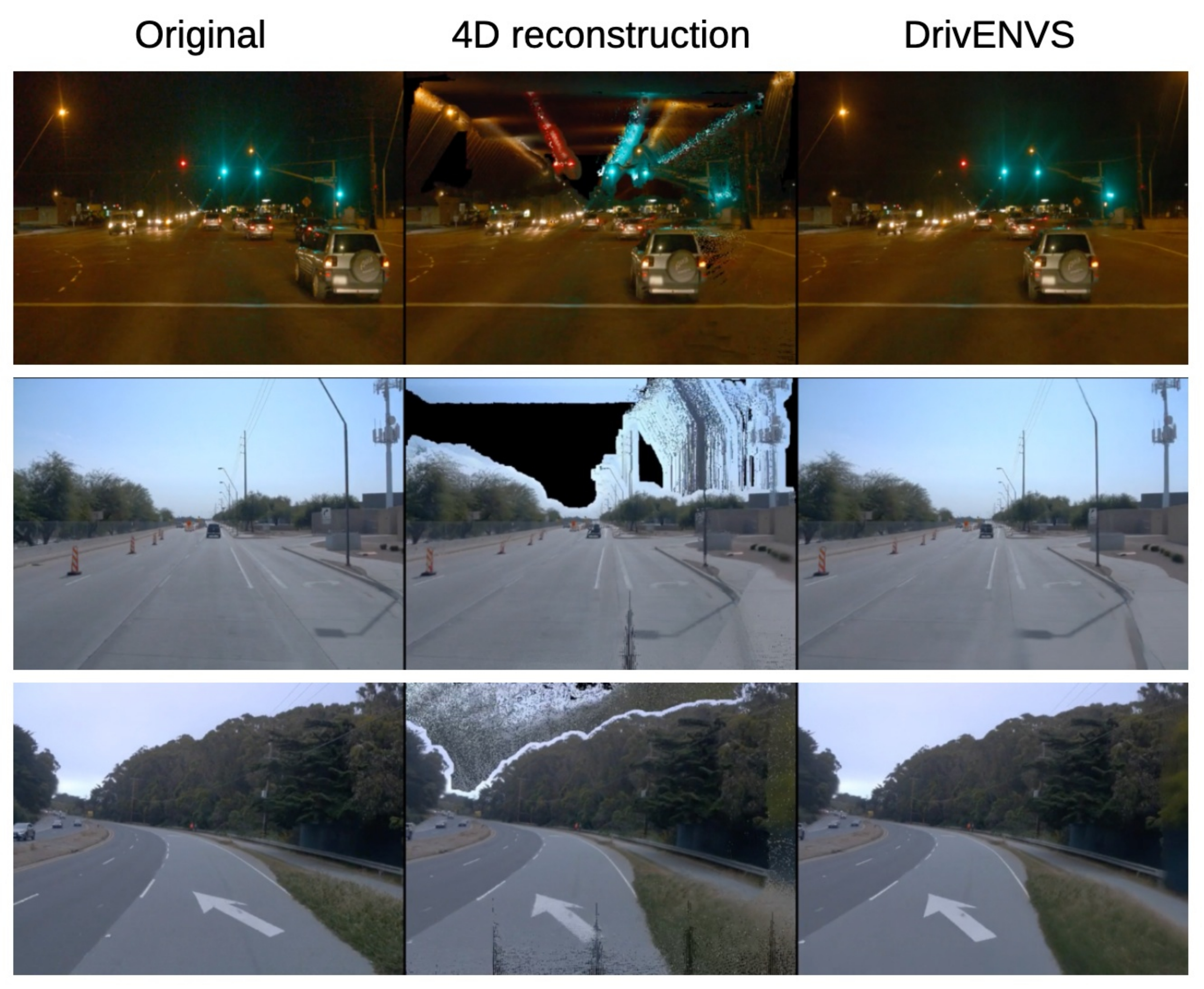}
  \caption{\textsc{\bf Lateral Shift Qualitative Results (Waymo Right 2 m.)}}
  \label{fig:fig-app-waymo_r2m}
\end{figure*}

\begin{figure*}[t]
\vspace*{-0.5em}
  \centering
  \includegraphics[width=0.9\linewidth]{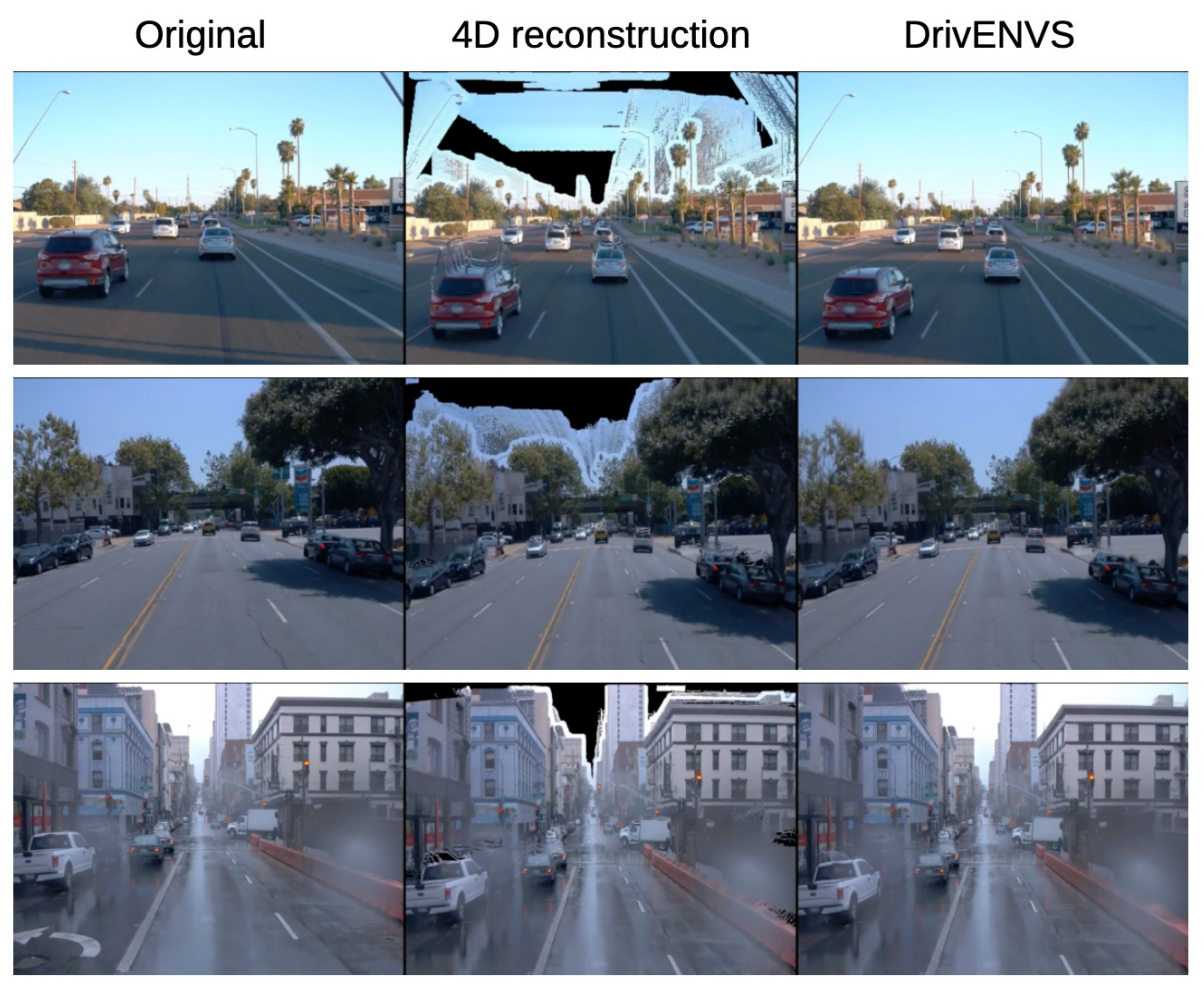}
  \caption{\textsc{\bf Lateral Shift Qualitative Results (Waymo Up 1 m.)}}
  \label{fig:fig-app-waymo_u1m}
\end{figure*}

\begin{figure*}[t]
\vspace*{-0.5em}
  \centering
  \includegraphics[width=0.9\linewidth]{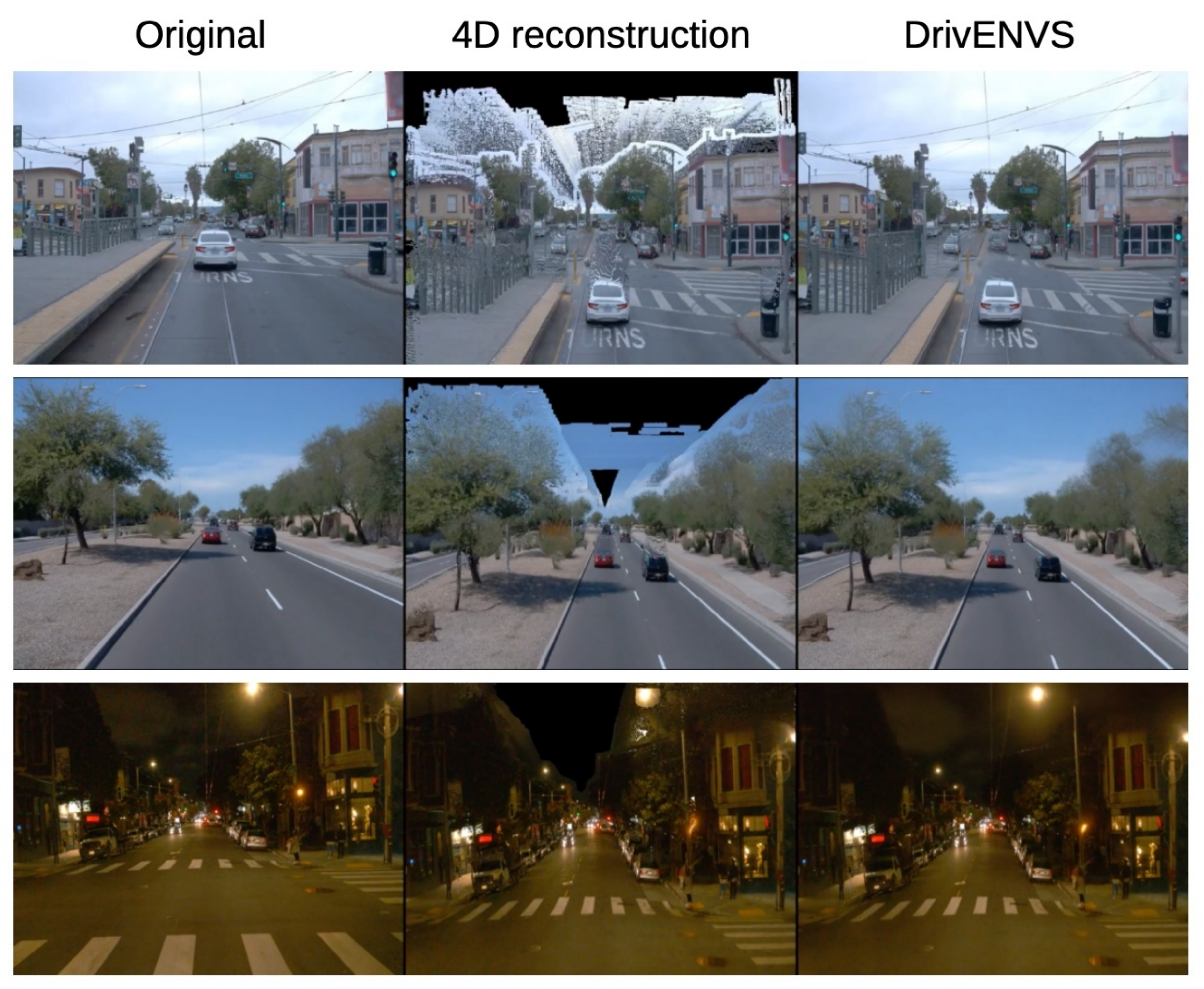}
  \caption{\textsc{\bf Lateral Shift Qualitative Results (Waymo Up 2 m.)}}
  \label{fig:fig-app-waymo_u2m}
\end{figure*}

The figures present qualitative results for \textsc{Left, Right,} and \textsc{Up} camera shifts of $(1~\mathrm{m}.)$ and $(2~\mathrm{m}.)$ on \textsc{nuScenes} (\cref{fig:fig-app-nusc_l1m},~\cref{fig:fig-app-nusc_l2m},~\cref{fig:fig-app-nusc_r1m},~\cref{fig:fig-app-nusc_r2m},~\cref{fig:fig-app-nusc_u1m},~\cref{fig:fig-app-nusc_u2m}) and \textsc{Waymo} (\cref{fig:fig-app-waymo_l1m},~\cref{fig:fig-app-waymo_l2m},~\cref{fig:fig-app-waymo_r1m},~\cref{fig:fig-app-waymo_r2m},~\cref{fig:fig-app-waymo_u1m},~\cref{fig:fig-app-waymo_u2m}). Each comparison shows the original frame, the coarse 4D-reconstruction rendering, and the corresponding \textsc{DrivENVS} output. Although the reconstruction establishes the target-view geometry, it contains holes, splatting artifacts, and incomplete disoccluded regions. \textsc{DrivENVS} consistently removes these artifacts and completes missing content while preserving scene layout, appearance, and viewpoint-dependent structure across both datasets, all shift directions, and the larger $(2~\mathrm{m}.)$ displacement.

\begin{table}[t]
    \centering
    \color{black}
    \arrayrulecolor{black}
    \captionsetup{
        labelfont={color=black},
        textfont={color=black}
    }
    \small
    \setlength{\tabcolsep}{6pt}

    \begin{tabular}{lrrrr}
        \toprule
        Translation
        & FID$\downarrow$
        & KID$\downarrow$
        & FVD$\downarrow$
        & Motion$\uparrow$ \\
        \midrule
        2\,m
        & \textbf{9.937} & \textbf{0.0071}
        & \textbf{150.522} & 98.303 \\
        3\,m
        & 15.288 & 0.0074 & 243.471 & \textbf{98.492} \\
        4\,m
        & 26.351 & 0.0083 & 476.962 & 97.897 \\
        \bottomrule
    \end{tabular}%
    \arrayrulecolor{black}

    \caption{\textbf{Larger-translation evaluation on Waymo.}
    The 2\,m row reproduces the submitted result;
    the 3\,m and 4\,m rows extend this setting.
    All offsets use the same frozen checkpoint without
    offset-specific fine-tuning.}
    \label{tab:larger_translation}
\vspace{-2em}
\end{table}

\begin{table*}[t]
\footnotesize
\centering
\setlength{\tabcolsep}{2pt}
\renewcommand{\arraystretch}{1.15}
\begin{tabular}{l l | c c c | c c c c c c}
\toprule
\multicolumn{11}{c}{
\textbf{Lateral Shift ($1\,\mathrm{m}$) -- \textsc{nuScenes}}
} \\
\midrule
\textbf{Method} & \textbf{Split} & \textbf{FID} & \textbf{KID} &
\textbf{FVD} & \textbf{Motion} & \textbf{Subject} &
\textbf{Background} & \textbf{Overall} & \textbf{Aesthetic} &
\textbf{Imaging} \\
\midrule
\multirow{4}{*}{\textsc{Difix3D}}
 & Left  & 5.240 & 0.0076 & 149.662 & 95.964 & 85.265 & 91.375 & 8.666 & 50.371 & 52.664 \\
 & Right & 5.811 & 0.0081 & 165.616 & 95.955 & 85.445 & 91.318 & 9.484 & 50.213 & 52.818 \\
 & Up    & 12.396 & 0.0065 & 198.196 & 95.285 & 85.638 & 91.847 & 7.338 & 53.032 & 56.373 \\
 & All   & 4.934 & 0.0058 & 132.731 & 95.043 & 85.427 & 91.474 & 8.631 & 50.993 & 53.670 \\
\midrule
\multirow{4}{*}{\textsc{Harmonizer}}
 & Left  & 5.761 & 0.0077 & 169.483 & 96.900 & 86.117 & 92.143 & 8.811 & 50.417 & 52.836 \\
 & Right & 5.880 & 0.0081 & 150.540 & 96.892 & 86.327 & 92.166 & 9.478 & 50.277 & 53.375 \\
 & Up    & 15.746 & 0.0064 & 263.839 & 96.266 & 86.774 & 92.827 & 8.087 & 53.286 & 56.975 \\
 & All   & 5.321 & 0.0054 & 139.622 & 96.691 & 86.363 & 92.327 & 9.011 & 51.099 & 54.095 \\
\midrule
\multirow{4}{*}{\textbf{\textsc{DrivENVS}}}
 & Left  & 6.349 & 0.0078 & 131.522 & 98.055 & 87.069 & 92.263 & 9.675 & 50.352 & 53.395 \\
 & Right & 6.382 & 0.0079 & 114.151 & 98.047 & 87.247 & 92.223 & 10.510 & 50.341 & 53.961 \\
 & Up    & 16.728 & 0.0063 & 218.978 & 98.393 & 87.359 & 92.786 & 8.293 & 52.643 & 57.527 \\
 & All   & 6.020 & 0.0058 & 106.489 & 98.216 & 87.209 & 92.382 & 9.632 & 50.934 & 54.662 \\
\bottomrule
\end{tabular}
\caption{{\bf Detailed results for \textsc{Lateral Shift} ($1\,\mathrm{m}$) on
\textsc{nuScenes}.}}
\label{tab:nuscenes:detailed_monocular_shift_1m}
\end{table*}

\begin{table*}[t]
\footnotesize
\centering
\setlength{\tabcolsep}{2pt}
\renewcommand{\arraystretch}{1.15}
\begin{tabular}{l l | c c c | c c c c c c}
\toprule
\multicolumn{11}{c}{
\textbf{Lateral Shift ($2\,\mathrm{m}$) -- \textsc{nuScenes}}
} \\
\midrule
\textbf{Method} & \textbf{Split} & \textbf{FID} & \textbf{KID} &
\textbf{FVD} & \textbf{Motion} & \textbf{Subject} &
\textbf{Background} & \textbf{Overall} & \textbf{Aesthetic} &
\textbf{Imaging} \\
\midrule
\multirow{4}{*}{\textsc{Difix3D}}
 & Left  & 9.132 & 0.0045 & 277.663 & 95.965 & 87.004 & 92.299 & 9.749 & 49.392 & 51.021 \\
 & Right & 9.380 & 0.0052 & 291.752 & 95.961 & 86.908 & 92.080 & 10.693 & 49.298 & 51.398 \\
 & Up    & 20.534 & 0.0145 & 398.547 & 95.245 & 87.228 & 92.404 & 8.753 & 51.930 & 54.860 \\
 & All   & 8.642 & 0.0050 & 255.994 & 95.034 & 87.025 & 92.244 & 9.849 & 50.001 & 52.136 \\
\midrule
\multirow{4}{*}{\textsc{Harmonizer}}
 & Left  & 10.366 & 0.0044 & 304.446 & 97.883 & 86.561 & 92.039 & 9.959 & 49.096 & 50.965 \\
 & Right & 9.794 & 0.0039 & 269.942 & 97.874 & 86.809 & 92.100 & 10.818 & 49.314 & 52.052 \\
 & Up    & 28.173 & 0.0171 & 446.559 & 98.139 & 87.681 & 92.757 & 8.501 & 53.415 & 56.644 \\
 & All   & 9.784 & 0.0039 & 256.448 & 97.944 & 86.938 & 92.244 & 9.909 & 50.274 & 52.812 \\
\midrule
\multirow{4}{*}{\textbf{\textsc{DrivENVS}}}
 & Left  & 12.448 & 0.0081 & 224.474 & 98.053 & 86.150 & 92.123 & 9.838 & 49.008 & 51.353 \\
 & Right & 11.106 & 0.0086 & 193.400 & 98.040 & 86.606 & 92.256 & 10.825 & 49.372 & 52.501 \\
 & Up    & 23.133 & 0.0094 & 381.384 & 98.340 & 86.993 & 92.410 & 8.667 & 52.084 & 56.965 \\
 & All   & 11.898 & 0.0078 & 186.106 & 98.121 & 86.534 & 92.245 & 9.909 & 49.925 & 53.206 \\
\bottomrule
\end{tabular}
\caption{{\bf Detailed results for \textsc{Lateral Shift} ($2\,\mathrm{m}$) on
\textsc{nuScenes}}.}
\label{tab:nuscenes:detailed_monocular_shift_2m}
\end{table*}

\begin{table*}[t]
\footnotesize
\centering
\setlength{\tabcolsep}{2pt}
\renewcommand{\arraystretch}{1.15}
\begin{tabular}{l l | c c c | c c c c c c}
\toprule
\multicolumn{11}{c}{
\textbf{Lateral Shift ($1\,\mathrm{m}$) -- \textsc{Waymo}}
} \\
\midrule
\textbf{Method} & \textbf{Split} & \textbf{FID} & \textbf{KID} &
\textbf{FVD} & \textbf{Motion} & \textbf{Subject} &
\textbf{Background} & \textbf{Overall} & \textbf{Aesthetic} &
\textbf{Imaging} \\
\midrule
\multirow{4}{*}{\textsc{Difix3D}}
 & Left  & 6.012 & 0.0065 & 110.413 & 95.632 & 90.960 & 93.608 & 8.547 & 53.402 & 61.960 \\
 & Right & 6.047 & 0.0064 & 109.328 & 95.615 & 90.801 & 93.547 & 6.839 & 53.204 & 61.783 \\
 & Up    & 11.636 & 0.0065 & 190.066 & 95.631 & 90.267 & 93.502 & 7.736 & 54.667 & 62.868 \\
 & All   & 4.850 & 0.0058 & 96.617 & 95.626 & 90.009 & 93.552 & 7.707 & 53.757 & 62.207 \\
\midrule
\multirow{4}{*}{\textsc{Harmonizer}}
 & Left  & 6.798 & 0.0068 & 158.381 & 97.541 & 91.922 & 93.625 & 8.544 & 53.089 & 62.050 \\
 & Right & 6.790 & 0.0063 & 138.011 & 97.531 & 91.753 & 93.273 & 6.857 & 53.129 & 61.899 \\
 & Up    & 13.768 & 0.0062 & 212.122 & 97.550 & 92.359 & 93.220 & 7.745 & 54.275 & 63.205 \\
 & All   & 5.876 & 0.0061 & 127.068 & 97.441 & 92.011 & 93.373 & 7.715 & 53.498 & 62.384 \\
\midrule
\multirow{4}{*}{\textbf{\textsc{DrivENVS}}}
 & Left  & 6.324 & 0.0067 & 99.528 & 98.440 & 92.597 & 94.926 & 9.207 & 52.123 & 66.493 \\
 & Right & 6.412 & 0.0063 & 88.982 & 98.403 & 92.423 & 94.700 & 7.579 & 51.958 & 66.287 \\
 & Up    & 12.865 & 0.0064 & 161.939 & 98.440 & 92.026 & 94.787 & 8.508 & 53.251 & 67.208 \\
 & All   & 5.401 & 0.0063 & 77.961 & 98.428 & 92.582 & 94.804 & 8.432 & 52.444 & 66.663 \\
\bottomrule
\end{tabular}
\caption{{\bf Detailed results for \textsc{Lateral Shift} ($1\,\mathrm{m}$) on
\textsc{Waymo}}.}
\label{tab:waymo:detailed_monocular_shift_1m}
\end{table*}

\begin{table*}[t]
\footnotesize
\centering
\setlength{\tabcolsep}{2pt}
\renewcommand{\arraystretch}{1.15}
\begin{tabular}{l l | c c c | c c c c c c}
\toprule
\multicolumn{11}{c}{
\textbf{Lateral Shift ($2\,\mathrm{m}$) -- \textsc{Waymo}}
} \\
\midrule
\textbf{Method} & \textbf{Split} & \textbf{FID} & \textbf{KID} &
\textbf{FVD} & \textbf{Motion} & \textbf{Subject} &
\textbf{Background} & \textbf{Overall} & \textbf{Aesthetic} &
\textbf{Imaging} \\
\midrule
\multirow{4}{*}{\textsc{Difix3D}}
 & Left  & 9.181 & 0.0020 & 188.888 & 95.565 & 91.641 & 91.355 & 8.873 & 52.504 & 60.753 \\
 & Right & 9.655 & 0.0023 & 209.499 & 95.533 & 91.269 & 91.226 & 7.061 & 51.990 & 60.118 \\
 & Up    & 21.423 & 0.0111 & 403.154 & 95.496 & 92.265 & 91.172 & 8.190 & 53.872 & 61.930 \\
 & All   & 8.659 & 0.0025 & 196.433 & 95.531 & 91.725 & 91.251 & 8.041 & 52.789 & 60.934 \\
\midrule
\multirow{4}{*}{\textsc{Harmonizer}}
 & Left  & 10.116 & 0.0020 & 247.638 & 97.425 & 91.526 & 91.050 & 8.743 & 52.339 & 60.645 \\
 & Right & 10.330 & 0.0021 & 258.171 & 97.381 & 91.135 & 91.007 & 7.008 & 52.062 & 60.108 \\
 & Up    & 25.560 & 0.0139 & 443.109 & 97.399 & 92.399 & 91.148 & 8.114 & 53.769 & 62.071 \\
 & All   & 10.037 & 0.0030 & 239.721 & 97.402 & 91.686 & 91.068 & 7.955 & 52.723 & 60.941 \\
\midrule
\multirow{4}{*}{\textbf{\textsc{DrivENVS}}}
 & Left  & 9.946 & 0.0055 & 164.965 & 98.338 & 91.080 & 92.541 & 9.443 & 51.309 & 65.304 \\
 & Right & 10.856 & 0.0057 & 168.237 & 98.267 & 90.530 & 92.156 & 7.895 & 50.889 & 64.443 \\
 & Up    & 24.201 & 0.0064 & 320.914 & 98.304 & 91.916 & 92.460 & 8.984 & 52.625 & 66.349 \\
 & All   & 9.937 & 0.0071 & 150.522 & 98.303 & 91.175 & 92.385 & 8.774 & 51.607 & 65.365 \\
\bottomrule
\end{tabular}
\caption{{\bf Detailed results for \textsc{Lateral Shift} ($2\,\mathrm{m}$) on
\textsc{Waymo}.}}
\label{tab:waymo:detailed_monocular_shift_2m}
\end{table*}

\subsection{Limitation}
{\color{black}
Incomplete geometry in the upstream 4D reconstruction can leave
missing car regions in coarse target views when source observations
do not cover the surfaces exposed by a viewpoint change
(~\cref{sec:app:sec:4drecon}). Reference conditioning helps complete these regions,
but faithful recovery remains uncertain without sufficient source
evidence. Developing more complete dynamic-scene reconstruction is
beyond the scope of our enhancement study. Trees, poles, and other
fine structures can also exhibit temporal instability due to depth
errors, changing visibility, and variation between generated frames.
Our temporal-context conditioning and flow-based consistency training
improve overall temporal quality (Table~\ref{tab:ablation_study}, rows~1 and~7), but residual flicker
in these structures remains a limitation.}
\subsection{Qualitative Results}
\label{sec:app:sec:quali}

\begin{center}
\fcolorbox{green!30!black}{green!5}{
    \parbox{0.9\linewidth}{
    \centering
    We provide \textbf{additional qualitative demo videos} \\ in our website
    }
}
\end{center}

\end{document}